\documentclass{article}

\usepackage{iclr2027_conference,times}

\usepackage{amsmath,amsfonts,bm}

\def\eqref#1{equation~\ref{#1}}

\def\1{\bm{1}}

\DeclareMathAlphabet{\mathsfit}{\encodingdefault}{\sfdefault}{m}{sl}
\SetMathAlphabet{\mathsfit}{bold}{\encodingdefault}{\sfdefault}{bx}{n}

\usepackage{latexsym}
\usepackage[T1]{fontenc}
\usepackage[utf8]{inputenc}
\usepackage{microtype}
\usepackage{inconsolata}
\usepackage{graphicx}
\graphicspath{{figs/}}
\usepackage{amsmath}

\newcommand{\AWEIGHTEGPO}{47.8}
\newcommand{\AWEIGHTEGPOB}{70.8}
\newcommand{\SFTEIGHTAVG}{15.5}
\newcommand{\SFTEIGHTBEST}{29.2}
\newcommand{\DAPOAVG}{51.8}
\newcommand{\DAPOBEST}{75.0}
\newcommand{\GSPOAVG}{52.5}
\newcommand{\GSPOBEST}{72.0}
\newcommand{\DAPOEIGHTAVG}{42.0}
\newcommand{\DAPOEIGHTBEST}{68.5}
\newcommand{\GSPOEIGHTAVG}{42.7}
\newcommand{\GSPOEIGHTBEST}{65.5}
\newcommand{\NOAPI}{54.8}
\newcommand{\NOAPIB}{72.6}
\newcommand{\NOFMT}{53.1}
\newcommand{\NOFMTB}{73.8}
\newcommand{\NOHALLU}{52.7}
\newcommand{\NOHALLUB}{71.4}
\usepackage{amssymb}
\usepackage{amsthm}

\usepackage{booktabs}
\usepackage{multirow}
\usepackage{makecell}
\usepackage{xcolor}
\usepackage{subcaption}
\usepackage{placeins}
\usepackage{float}
\usepackage{wrapfig}
\usepackage{hyperref}
\hypersetup{hidelinks}
\usepackage{url}
\usepackage{tikz}
\usetikzlibrary{positioning, arrows.meta, calc, fit, shapes.geometric, backgrounds, decorations.pathreplacing}

\iclrfinalcopy

\title{AnyTool-Agent: API-Guided Tool Use\\
       for Data-Scarce Ecosystems via\\
       Execution-Grounded Policy Optimization}

\author{
\textbf{Haowen Gao\textsuperscript{1,2},
Shasha Guo\textsuperscript{1},
Liang Pang\textsuperscript{1}\thanks{Corresponding author.},} \\
\textbf{Haoran Chen\textsuperscript{3},
Zhaoyang Liu\textsuperscript{3},
Huawei Shen\textsuperscript{1},
Xueqi Cheng\textsuperscript{1}} \\
\\
\textsuperscript{1} State Key Laboratory of AI Safety, Institute of Computing Technology, CAS, Beijing, China \\
\textsuperscript{2} University of Chinese Academy of Sciences, Beijing, China \\
\textsuperscript{3} Alibaba Token Foundry, Beijing, China \\
\\
{\small\texttt{gaohaowen23s@ict.ac.cn, pangliang@ict.ac.cn}}%
}

\makeatletter
\g@addto@macro\normalsize{%
  \setlength\abovedisplayskip{4pt plus 1pt minus 2pt}%
  \setlength\belowdisplayskip{4pt plus 1pt minus 2pt}%
  \setlength\abovedisplayshortskip{2pt plus 1pt}%
  \setlength\belowdisplayshortskip{2pt plus 1pt}%
}
\newcommand{\needroom}[1]{%
  \par
  \dimen@=#1\relax
  \advance\dimen@\pagetotal
  \ifdim\dimen@>\pagegoal
    \break
  \fi
}
\makeatother
\begin{document}
\maketitle
\lhead{}
\raggedbottom
\setlength{\parfillskip}{0pt plus 0.52\textwidth}
\clubpenalty=10000
\widowpenalty=10000
\displaywidowpenalty=10000

\begin{abstract}
Adapting tool-using agents to new API ecosystems presents two challenges. First, the scarcity of demonstrations involving unfamiliar APIs limits the initial policy's ability to generate successful trajectories. Under binary outcome rewards, GRPO assigns zero advantages when all rollouts in a group fail. Second, vanilla GRPO assigns a uniform trajectory-level advantage across generated tokens, overlooking differences among necessary, redundant, and erroneous API calls. We introduce \textbf{AnyTool-Agent}, a two-stage framework that leverages API specifications and sandbox execution to address these challenges. \textit{API-Guided Compositional Synthesis} constructs tasks bottom-up from target API combinations and existing environment entities. Expert trajectories that pass semantic verification provide supervised fine-tuning demonstrations, while their core API sequences, after successful replay in fresh sandboxes, provide verified references for reinforcement learning. \textit{Execution-Grounded Policy Optimization (EGPO)} combines reference matching, deterministic execution feedback, and within-group scarcity weighting of reference APIs to score actions without additional model inference during RL. Centered action scores multiplicatively reweight the outcome advantage while preserving the sum of action-level advantages within each trajectory. On AppWorld, our synthesis method covers $2.4\times$ as many distinct APIs as random exploration at 800 retained tasks per method. Compared with an AppWorld adaptation of APIGen-MT, our method yields $2.16\times$ as many verified demonstrations per recorded token and, under matched demonstration counts and SFT budgets, improves SFT avg@4 by 10.26 percentage points. Across three backbones on AppWorld and two on BFCL multi-turn, EGPO improves avg@4 over vanilla GRPO by 2.53--6.60 and 3.81--7.38 percentage points, respectively, from matched SFT initializations.
\end{abstract}

\section{Introduction}
\label{sec:introduction}

\begin{figure*}[!t]
    \centering    \includegraphics[width=0.94\textwidth]{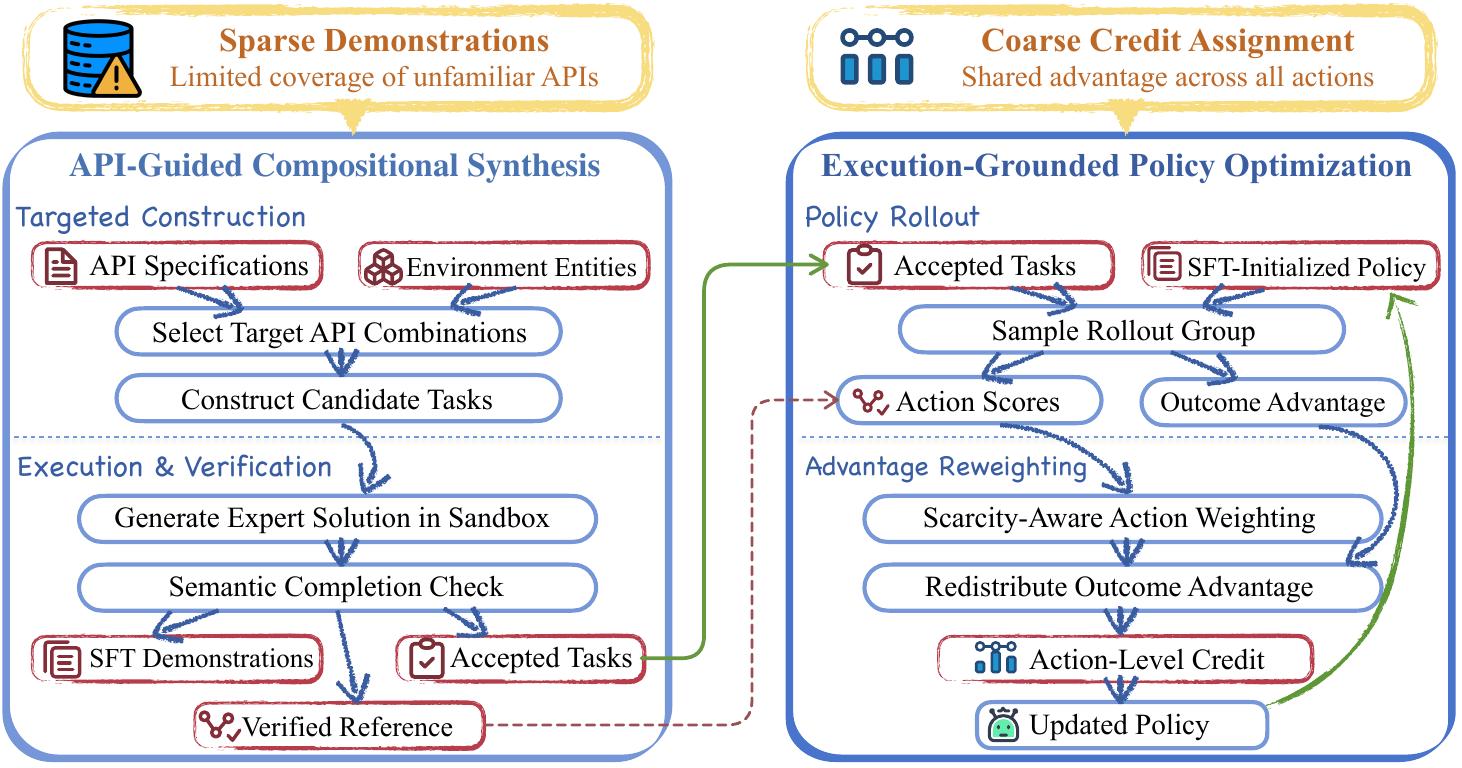}
    \captionsetup{skip=4pt}
    \caption{Overview of AnyTool-Agent. \textbf{Left}: API-Guided Compositional Synthesis selects target API combinations and grounds tasks in existing sandbox entities. Full expert trajectories that pass semantic verification provide SFT demonstrations. Core API sequences that replay successfully in a fresh sandbox provide verified RL references. \textbf{Right}: Execution-Grounded Policy Optimization (EGPO) uses these references and sandbox feedback to score actions. Centered action scores multiplicatively redistribute the GRPO outcome advantage across actions.}
    \label{fig:framework_overview}
\end{figure*}

Tool-using agents can complete multi-step tasks in external environments by interleaving reasoning with API calls~\citep{react,toolformer,gorilla,toolllm,anytool,deepagent}. Supervised fine-tuning (SFT) on representative demonstrations can equip agents with these capabilities, while ToolRL and ReTool demonstrate the benefits of reinforcement learning (RL) for tool use~\citep{toolrl,retool}. We study agent adaptation to new API ecosystems with available API specifications and sandbox access but scarce task demonstrations. For example, a cross-application approval request requires an agent to locate relevant records and execute state-changing operations in sequence. An agent unfamiliar with these APIs may find the records yet fail to carry out the required state changes.

This setting presents two challenges for policy learning. First, scarce demonstrations limit the initial policy's exposure to unfamiliar API combinations. Manually annotating cross-application tasks is costly because valid solutions depend on environment-specific entities and states. Prior work reduces annotation effort through automated task synthesis and exploration-based task discovery. APIGen-MT constructs verified blueprints to guide simulated interactions~\citep{apigen_mt}, while Toucan synthesizes and validates tool-use trajectories in real MCP environments~\citep{toucan}. Exploration-based approaches such as AgentEvolver and Voyager discover tasks through environment interaction~\citep{agentevolver,voyager}, with coverage depending on the interactions explored. Task validity alone, however, does not ensure that demonstrations cover the API combinations needed for adaptation. When such combinations are underrepresented, the initial policy may fail on every rollout in a group. Under binary outcome rewards, this yields zero group-relative advantages and no outcome-based learning signal for vanilla GRPO.

Second, even when informative outcome advantages are available, vanilla GRPO provides only coarse-grained credit assignment for multi-step tool use. It assigns the same trajectory-level advantage to every generated token~\citep{grpo}, potentially penalizing useful calls in failed trajectories and reinforcing redundant calls in successful ones. Process supervision can differentiate intermediate steps~\citep{prm_lets_verify}, but learned evaluators incur additional inference costs and may introduce scoring errors~\citep{tamingjudge,trm}. Other approaches, such as GiGPO and SALT, derive step-level credit from sampled trajectories through recurrent environment states and trajectory graphs, respectively~\citep{gigpo,salt}. In API-based environments, verified references and deterministic execution feedback offer a complementary source of action-level evidence. Incorporating local scores into policy optimization, however, requires careful consideration of their scale relative to the outcome advantage. With a fixed additive coefficient, the same local adjustment may be negligible for a large outcome advantage yet dominate a smaller one and even reverse its sign. These considerations motivate action-level feedback grounded in execution, with its strength scaled to the magnitude of the outcome advantage.

API specifications and sandbox execution provide complementary sources of supervision: API specifications guide the selection of target API combinations, while sandbox execution supports demonstration verification and action-level credit assignment. We introduce \textbf{AnyTool-Agent}, which combines \textit{API-Guided Compositional Synthesis} with \textit{Execution-Grounded Policy Optimization (EGPO)} (Figure~\ref{fig:framework_overview}). The first stage constructs tasks bottom-up by selecting target API combinations and grounding them in existing environment entities, making API coverage an explicit design objective. Expert trajectories that pass semantic verification provide SFT demonstrations, while their core API sequences, after successful replay in fresh sandboxes, provide verified references for RL. In the second stage, EGPO estimates action-level credit without additional model inference during RL, combining reference matching, deterministic execution feedback, and within-group scarcity weighting for infrequently visited reference APIs. EGPO centers these scores within each trajectory and multiplicatively reweights the outcome advantage, scaling local adjustments with its magnitude while preserving the sum of action-level advantages and, under positive reweighting factors, the sign of the outcome advantage. The two stages thus address complementary aspects of policy learning: obtaining informative outcome advantages and allocating them across actions.

We evaluate AnyTool-Agent on AppWorld~\citep{appworld} and BFCL multi-turn~\citep{bfcl} using three backbone models. On AppWorld, our synthesis pipeline covers 325 distinct APIs, compared with 135 under random exploration at 800 retained tasks per method. Compared with an AppWorld adaptation of APIGen-MT, our pipeline yields $2.16\times$ as many verified demonstrations per recorded token and improves SFT avg@4 by 10.26 percentage points under matched demonstration counts and SFT budgets. SFT on our synthesized data also reduces the mean fraction of all-failure groups during GRPO training on AppWorld from approximately 64\% to 41\% for Qwen3-4B and from 67\% to 55\% for Qwen3-8B, increasing the availability of informative outcome advantages. Starting from identical SFT initializations within each comparison, EGPO improves avg@4 over vanilla GRPO by 2.53--6.60 percentage points on AppWorld and 3.81--7.38 on BFCL multi-turn. Controlled experiments further support the use of multiplicative reweighting and scarcity weighting, while analysis of sampled trajectories shows fewer redundant query loops under EGPO.

\textbf{Main Contributions.} (1) We propose \textbf{API-Guided Compositional Synthesis}, which constructs entity-grounded tasks around explicitly selected API combinations, yielding both SFT demonstrations and verified RL references.
(2) We introduce \textbf{Execution-Grounded Policy Optimization (EGPO)}, which estimates action-level credit from reference matching, deterministic execution feedback, and within-group scarcity weighting without additional model inference during RL. Multiplicative reweighting scales local adjustments with the magnitude of the outcome advantage while preserving the sum of action-level advantages within each trajectory.
(3) We demonstrate the complementary benefits of targeted data synthesis and execution-grounded credit assignment on AppWorld and BFCL multi-turn. Matched training comparisons establish the downstream benefits of our synthesized demonstrations, while controlled RL experiments and trajectory-level analyses support the effectiveness of outcome-conditioned credit allocation.

\section{Methodology}
\label{sec:methodology}

\subsection{Framework Overview}
As illustrated in Figure~\ref{fig:framework_overview}, AnyTool-Agent adapts a tool-use policy to a new API ecosystem in two stages. \textit{API-Guided Compositional Synthesis} (\S\ref{subsec:data_curation}) constructs tasks around target API combinations using API specifications and existing environment entities. Full expert trajectories generated in the sandbox form the SFT dataset after execution checks, semantic verification, and export checks (Appendix~\ref{app:data_pipeline}). Core action sequences extracted from verified expert trajectories are re-executed in fresh sandboxes, with successful replays retained as verified reference trajectories $\tau_{\mathrm{GT}}^*$. For synthesized RL tasks, task-specific outcome checks are also constructed from verified executions and fixed before training. \textit{Execution-Grounded Policy Optimization (EGPO)} (\S\ref{subsec:egpo}) scores actions using these references and deterministic execution feedback, then updates the SFT-initialized policy by multiplicatively reweighting the GRPO outcome advantage.

\subsection{API-Guided Compositional Synthesis}
\label{subsec:data_curation}

Our synthesis pipeline constructs training tasks around selected API combinations and grounds them in the initial state of an executable sandbox. The specifications identify the capabilities available to an agent, while the sandbox supplies existing entities and their attributes for task construction. The pipeline proceeds in three steps: \textit{targeted task construction}, \textit{execution and semantic verification}, and \textit{reference trajectory construction}.

\paragraph{Targeted Task Construction.}
Given the API specifications, a selector samples a target API combination $c$ using three strategies: (1) single-app combinations involving 1--3 APIs, (2) cross-app combinations spanning 2--4 applications, and (3) complex combinations involving at least four applications with data dependencies. By specifying the target capabilities before instruction generation, we explicitly control which API combinations the synthesized tasks are designed to exercise. For each combination $c$, we inspect the initial sandbox state and retrieve relevant records accessible through the selected APIs. Conditioned on $c$, the API specifications, and the retrieved records, a generator constructs a natural language instruction $q$. Entities are described through attributes such as relationships, timestamps, and status, requiring the agent to resolve their identifiers through API interaction. For example, combining Simple Note's \texttt{show\_note} with Spotify's \texttt{review\_playlist} yields a task that requests five-star reviews for all unreviewed playlists using the content of an existing note. The output of the former API supplies the review content for the latter, establishing a cross-application data dependency.

\paragraph{Execution and Semantic Verification.}
A synthesized instruction may remain infeasible or incompatible with its target API combination even when grounded in existing entities. An expert model therefore executes $q$ in the sandbox, producing a full trajectory of reasoning, actions, and observations. The sandbox checks that each call operates on the state produced by preceding calls and that recorded transitions agree with returned observations. Execution consistency, however, does not guarantee task completion. Since synthesized tasks lack predefined task-specific checkers, a separate LLM-based verification pass examines the instruction and observed trajectory after expert execution, assessing task completion, API usage, and execution quality. It accepts alternative solutions that satisfy the task requirements. We retain a candidate only if it passes the execution checks and achieves a semantic verification score $s_{\mathrm{judge}}\geq0.85$, where $s_{\mathrm{judge}}\in[0,1]$ (Appendix~\ref{app:prompts}). This score is used for data filtering rather than as the RL outcome reward.

\paragraph{Reference Trajectory Construction.}
A retained expert trajectory may still contain failed calls or redundant steps. We extract a core action sequence by removing failed and unnecessary repeated calls and binding identifiers to values returned by the APIs. We then re-execute this sequence in a fresh sandbox and retain the resulting trajectory as a verified reference $\tau_{\mathrm{GT}}^*$ only if the replay succeeds. The verified data support both training stages. SFT uses full expert trajectories that pass the export checks, preserving their reasoning and interaction traces (Appendix~\ref{app:data_pipeline}). A subset of verified tasks with successful replays enters the RL pool. For these tasks, we construct deterministic outcome checks from verified executions by specifying required state changes and expected answers where applicable. These conditions are semantically verified during data synthesis and fixed before RL (Appendix~\ref{app:ref_traj}). At rollout completion, the outcome checker determines the terminal reward, while $\tau_{\mathrm{GT}}^*$ provides reference information for action-level credit assignment in EGPO.

\begin{figure}[!t]
    \centering
    \includegraphics[width=1.00\textwidth]{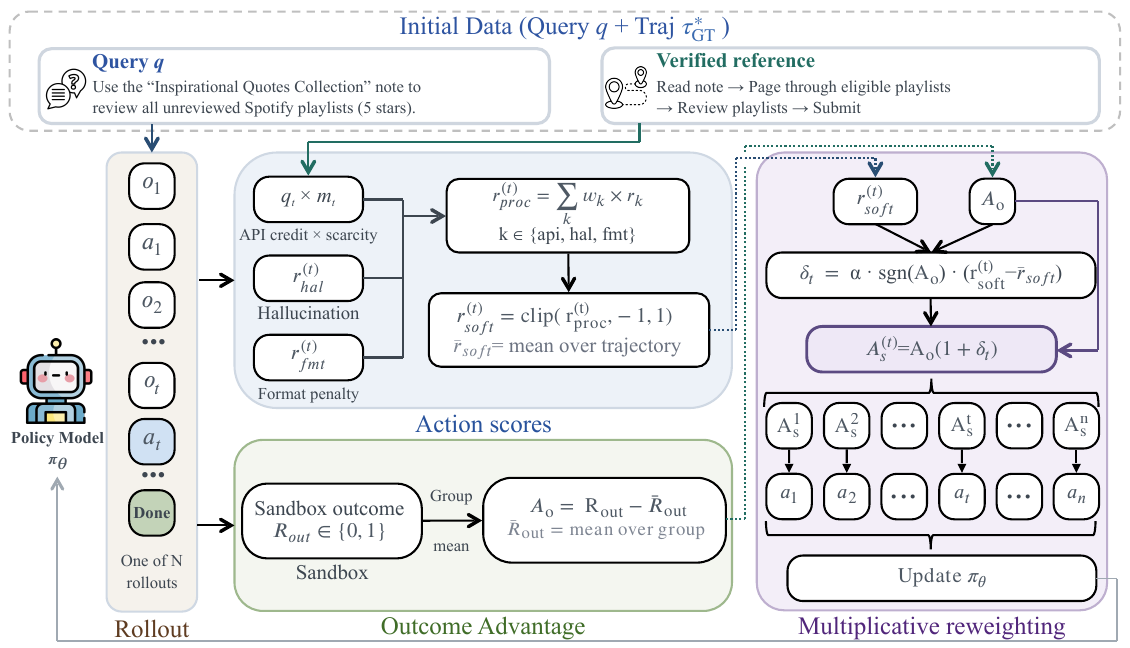}
    \captionsetup{skip=3pt}
    \caption{EGPO rescales the outcome advantage. Given a query $q$, the rollout is compared against the verified reference $\tau^*_\text{GT}$ to estimate action-level credit from scarcity-weighted API hits, hallucination, and format. Within-trajectory mean centering preserves the sum of the \mbox{action-level advantages after multiplicative reweighting.}}
    \label{fig:egpo_reward}
\end{figure}

\needroom{6\baselineskip}
\subsection{Execution-Grounded Policy Optimization (EGPO)}
\label{subsec:egpo}

Following a mean-only variant of GRPO~\citep{grpo}, we sample $N$ rollouts for each query $q$ and compute the outcome advantage as $A_o^{(b)}=R^{(b)}-\bar R$, where $R^{(b)}\in\{0,1\}$ is the terminal reward of rollout $b$ and $\bar R$ is the mean reward of the group. We omit the rollout index when discussing individual trajectories. Assigning this advantage uniformly to generated tokens overlooks differences in the contributions of individual actions to task completion. EGPO retains the binary terminal reward and uses execution-grounded action scores to redistribute the resulting outcome advantage. As shown in Figure~\ref{fig:egpo_reward}, EGPO combines three components: \textit{execution-grounded action scoring}, \textit{scarcity weighting}, and \textit{multiplicative advantage reweighting}, without additional model inference for action scoring during RL.

\paragraph{Execution-grounded Action Scoring.}
\label{subsubsec:process_rewards}

An action denotes a single agent-generated interaction step, which may contain multiple API calls. We estimate its relative contribution using the verified reference trajectory from Section~\ref{subsec:data_curation} and deterministic feedback on execution and format. For action $t$, we define the action score as
\begin{equation}
r_{\mathrm{proc}}^{(t)}=w_{\mathrm{api}}r_{\mathrm{api}}^{(t)}+w_{\mathrm{hal}}r_{\mathrm{hal}}^{(t)}+w_{\mathrm{fmt}}r_{\mathrm{fmt}}^{(t)}.
\end{equation}
The three terms represent API-hit credit, hallucination penalties, and format penalties, respectively. We extract the reference API set from $\tau_{\mathrm{GT}}^*$ and expand it with the corresponding specification-query APIs. A first hit receives credit according to API type, with higher credit for state-changing operations than for information retrieval and specification queries. A repeated hit receives discounted credit only when its call arguments differ and its resulting observation changes substantively, and zero otherwise. Invalid API calls, execution errors on reference APIs, and degenerate loops receive penalties, while the format term penalizes violations of the interaction protocol. The terminal action receives positive credit for successful task completion and a penalty for failure, as determined by the task checker. Reference matching estimates action relevance rather than definitive action correctness: valid operations outside the expanded reference set receive no match credit but may still contribute to task completion. Appendix~\ref{app:reward_details} provides the detailed scoring rules and weights, and Appendix~\ref{app:aggregation_order} specifies the scoring order, including the shared call-credit accumulator.

\paragraph{Scarcity Weighting.}
\label{subsubsec:scarcity}

APIs reached by nearly all rollouts provide little contrast in visitation, whereas reference APIs reached by only a few rollouts identify operations on a verified solution path that the policy has not consistently reached. We therefore weight reference matches by their within-group scarcity. For a group of $N$ rollouts, let $h_c^{(b)}\in\{0,1\}$ indicate whether rollout $b$ invokes API $c$, and let $\mu_c$ and $\sigma_c$ denote the mean and standard deviation of these indicators. For APIs reached by at least one rollout ($\mu_c>0$), we define the scarcity multiplier as
\begin{equation}
\omega_c=\operatorname{clip}\!\left(\frac{1-\mu_c}{\sigma_c+\epsilon},0,\kappa\right).
\label{eq:scarcity}
\end{equation}
Here, $\epsilon$ ensures numerical stability and $\kappa$ caps the multiplier. Reference APIs visited by all rollouts receive a zero scarcity multiplier for first hits, whereas APIs missed by all rollouts provide no match credit. For normal calls, we first aggregate call credits by taking their maximum with zero, then multiply the aggregated credit by the largest scarcity weight among reference APIs first hit in the action, or by one if no reference API is first hit. This avoids repeated scarcity credit for the same API while reallocating credit among reference APIs reached within the group. Appendix~\ref{app:aggregation_order} details the aggregation and scoring order.

\begin{table*}[!t]
\centering
\small
\renewcommand{\arraystretch}{0.92}
\resizebox{0.90\textwidth}{!}{%
\begin{tabular}{@{}l l cc cc@{}}
\toprule
& & \multicolumn{2}{c}{\textbf{AppWorld TGC (\%)}} & \multicolumn{2}{c}{\textbf{BFCL Acc (\%)}} \\
\cmidrule(lr){3-4} \cmidrule(lr){5-6}
\textbf{Method} & \textbf{Model} & avg@4 & best@4 & avg@4 & best@4 \\
\midrule
\multicolumn{6}{l}{\textit{Proprietary chat models (zero-shot reference)}} \\
\quad Qwen3.7-Max & Qwen3.7-Max & 68.5 & 83.3 & 56.88 & 73.00 \\
\quad GLM-5.2 & GLM-5.2 & 62.9 & 78.6 & 53.75 & 72.00 \\
\quad DeepSeek-V4-Pro & DeepSeek-V4-Pro & 47.2 & 72.0 & 59.75 & 73.50 \\
\quad Qwen3.5-Plus & Qwen3.5-Plus & 49.3 & 62.5 & 52.38 & 69.25 \\
\midrule
\multicolumn{6}{l}{\textit{Open-weight chat model (zero-shot reference)}} \\
\quad Qwen3-32B & Qwen3-32B & 14.6 & 26.2 & 54.25 & 68.00 \\
\midrule
\multicolumn{6}{l}{\textit{AnyTool-Agent (Qwen3-4B)}} \\
\quad Zero-shot & Qwen3-4B & 5.4 & 11.9 & 21.63 & 27.50 \\
\quad + Data Synthesis + SFT & Qwen3-4B & 18.90 & 32.74 & 42.75 & 61.50 \\
\quad\quad + Vanilla GRPO & Qwen3-4B & 53.72 & 75.00 & 49.75 & 70.25 \\
\quad\quad + DAPO & Qwen3-4B & \DAPOAVG & \DAPOBEST & 50.75 & 67.75 \\
\quad\quad + GSPO & Qwen3-4B & \GSPOAVG & \GSPOBEST & 53.00 & 70.75 \\
\quad\quad + GiGPO & Qwen3-4B & 53.42 & 70.83 & 56.06 & 72.75 \\
\quad\quad + SALT & Qwen3-4B & 48.07 & 71.43 & 53.50 & 71.50 \\
\quad\quad + EGPO (Ours) & Qwen3-4B & \textbf{56.25} & \textbf{77.38} & \textbf{57.13} & \textbf{74.00} \\
\midrule
\multicolumn{6}{l}{\textit{AnyTool-Agent (Qwen3-8B)}} \\
\quad Zero-shot & Qwen3-8B & 6.5 & 14.3 & 39.75 & 56.00 \\
\quad + Data Synthesis + SFT & Qwen3-8B & \SFTEIGHTAVG & \SFTEIGHTBEST & 48.94 & 67.50 \\
\quad\quad + Vanilla GRPO & Qwen3-8B & 41.2 & 66.7 & 54.88 & 72.25 \\
\quad\quad + DAPO & Qwen3-8B & \DAPOEIGHTAVG & \DAPOEIGHTBEST & 54.31 & 69.75 \\
\quad\quad + GSPO & Qwen3-8B & \GSPOEIGHTAVG & \GSPOEIGHTBEST & 53.75 & 71.25 \\
\quad\quad + EGPO (Ours) & Qwen3-8B & \AWEIGHTEGPO & \AWEIGHTEGPOB & 58.69 & 73.00 \\
\bottomrule
\end{tabular}}
\caption{Results on AppWorld test-normal and the official BFCL multi-turn evaluation set.}
\label{tab:main_results}
\end{table*}

\paragraph{Multiplicative Advantage Reweighting.}
\label{subsubsec:reweighting}
After applying scarcity weighting, we clip the resulting action scores to $[-1,1]$, center them within each trajectory, and use them to multiplicatively reweight the outcome advantage:
\begin{gather}
r_{\mathrm{soft}}^{(t)}=\operatorname{clip}\!\left(r_{\mathrm{proc}}^{(t)},-1,1\right),\qquad
\delta^{(t)}=\alpha\,\operatorname{sgn}(A_o)\left(r_{\mathrm{soft}}^{(t)}-\bar r_{\mathrm{soft}}\right),
\label{eq:delta}\\
A_s^{(t)}=A_o\left(1+\delta^{(t)}\right).
\label{eq:step_adv}
\end{gather}
Here, $\bar r_{\mathrm{soft}}=\frac{1}{T}\sum_{t=1}^{T}r_{\mathrm{soft}}^{(t)}$ is the mean clipped score over the $T$ actions in a trajectory, and $\alpha$ controls the reweighting strength. Unlike adjustments with a fixed additive coefficient, EGPO scales action-level feedback with the magnitude of the outcome advantage. When $A_o>0$, above-average scores amplify positive advantages; when $A_o<0$, they increase action advantages, attenuating their negative magnitude whenever the reweighting factors remain positive. Below-average scores have the opposite effect. When $A_o=0$, all action-level advantages remain zero.

Since the centered action scores sum to zero, EGPO preserves the sum of action-level advantages, $\sum_{t=1}^{T}A_s^{(t)}=TA_o$. Moreover, the sign of the outcome advantage is preserved whenever $1+\delta^{(t)}>0$, for which Appendix~\ref{app:theory:preserve} derives a sufficient condition. We assign $A_s^{(t)}$ to each generated token belonging to action $t$; the sum-preservation property therefore applies to action-level advantages rather than their token-weighted sum. Substituting these advantages into the GRPO objective with KL regularization yields
\begingroup
\small
\begin{equation}
\mathcal{J}(\theta)=\mathbb{E}\!\left[\frac{1}{N}\sum_{b=1}^{N}\frac{1}{L^{(b)}}\sum_{i=1}^{L^{(b)}}\min\!\left(\rho_i^{(b)}A_{s,i}^{(b)},\operatorname{clip}\!\left(\rho_i^{(b)},1-\varepsilon_{-},1+\varepsilon_{+}\right)A_{s,i}^{(b)}\right)-\beta\,\mathbb{D}_{\mathrm{KL}}\!\left[\pi_\theta\,\|\,\pi_{\mathrm{ref}}\right]\right].
\label{eq:egpo_obj}
\end{equation}
\endgroup
Here, $L^{(b)}$ counts agent-generated tokens in rollout $b$, and $A_{s,i}^{(b)}$ is the advantage of the action containing token $i$. The ratio $\rho_i^{(b)}=\frac{\pi_\theta(o_i^{(b)}\mid h_i^{(b)})}{\pi_{\theta_{\mathrm{old}}}(o_i^{(b)}\mid h_i^{(b)})}$ compares the current and rollout policies given the interaction history $h_i^{(b)}$, including the query, prior tokens, and observations. The lower and upper clipping thresholds are controlled by $\varepsilon_{-}$ and $\varepsilon_{+}$, while $\beta$ controls KL regularization against $\pi_{\mathrm{ref}}$.

\begin{figure}[!t]
    \centering
    \includegraphics[width=\linewidth]{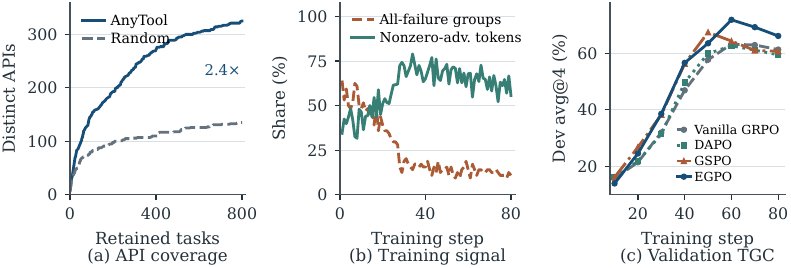}
    \caption{AppWorld results. \textbf{(a)} At 800 retained tasks per method, AnyTool covers $2.4\times$ as many APIs as random exploration. \textbf{(b)} Shares of all-failure groups and tokens with nonzero advantages during EGPO training. \textbf{(c)} Development avg@4 during Qwen3-4B training.}
    \label{fig:coverage}
\end{figure}

\section{Experiments}
\label{sec:experiments}

\subsection{Experimental Setup}

\textbf{Benchmarks.} We evaluate on AppWorld~\citep{appworld} (168 test-normal tasks) and BFCL multi-turn~\citep{bfcl} (800 instances), with typical horizons of 10--30 and 2--5 API calls. AppWorld synthesis uses training sandboxes and public API specifications; BFCL evaluation queries and solutions are excluded from training (Appendix~\ref{app:data_benchmarks}).

\textbf{Models and Baselines.} We use Qwen3-4B-Instruct-2507 and Qwen3-8B-Base~\citep{qwen3} on both benchmarks, and Qwen3.5-9B on AppWorld. Alongside zero-shot and SFT results, we compare EGPO with vanilla GRPO across all backbones, DAPO~\citep{dapo} and GSPO~\citep{gspo} on 4B/8B, and fine-grained credit assignment methods GiGPO~\citep{gigpo} and SALT~\citep{salt} on 4B. RL methods share the SFT initialization, task pool, rollout group size, and evaluation protocol within each comparison. External chat models provide zero-shot capability references. For training settings and baseline adaptations, see Appendices~\ref{app:impl_details} and~\ref{app:baseline_adaptations}.

\textbf{Evaluation Protocol.} We measure task goal completion (TGC) on AppWorld and multi-turn accuracy on BFCL. For each task, we sample four rollouts at temperature 0.7 and compute avg@4 as the mean success rate and best@4 as whether any rollout succeeds. We report both metrics averaged over evaluation tasks. Checkpoints are selected by avg@4 on the AppWorld dev split (57 tasks) or a separate BFCL synthetic validation set, then evaluated on held-out tasks.

\subsection{Main Results}
\label{subsec:main_results}

\paragraph{Compositional synthesis improves API coverage and downstream learning.}
At 800 retained tasks per method, our synthesis pipeline covers $2.4\times$ as many distinct APIs as random exploration under the same sandbox, grader, and post-filter (Figure~\ref{fig:coverage}a). This highlights the benefit of selecting target API combinations before task construction rather than relying on exploration to discover them. Compared with an AppWorld adaptation of APIGen-MT, our pipeline achieves broader business-API coverage and yields $2.16\times$ as many verified demonstrations per recorded token (Table~\ref{tab:synthesis_comparison}a). More importantly, the advantage extends beyond generation efficiency. With matched demonstration counts, supervised target-token budgets, and SFT update counts, our data improve SFT avg@4 by 10.26 percentage points (Table~\ref{tab:synthesis_comparison}b). The advantage of targeted synthesis persists after EGPO training on matched RL tasks and references, with avg@4 reaching 55.36\% compared with 51.04\% for APIGen-MT, a gain of 4.32 percentage points.

\begin{table}[!t]
\centering\small
\setlength{\tabcolsep}{4pt}
\begin{minipage}[t]{0.48\linewidth}
\centering
\begin{tabular}{@{}lrr@{}}
\toprule
\textbf{Metric} & \textbf{APIGen-MT} & \textbf{AnyTool} \\
\midrule
Verified demonstrations & 197 & \textbf{399} \\
Distinct business APIs & 119 & \textbf{194} \\
Recorded tokens (M) & 264.47 & \textbf{247.53} \\
Demos / 1M tokens & 0.745 & \textbf{1.612} \\
\bottomrule
\end{tabular}
\subcaption{Synthesis (1,500 initial candidates per method).}\label{tab:synthesis_prefixes}
\end{minipage}\hfill
\begin{minipage}[t]{0.48\linewidth}
\centering
\begin{tabular}{@{}lrr@{}}
\toprule
\textbf{Metric (\%)} & \textbf{APIGen-MT} & \textbf{AnyTool} \\
\midrule
SFT avg@4 & 26.79 & \textbf{37.05} \\
SFT best@4 & 47.02 & \textbf{64.29} \\
SFT + EGPO avg@4 & 51.04 & \textbf{55.36} \\
SFT + EGPO best@4 & 70.83 & \textbf{75.60} \\
\bottomrule
\end{tabular}
\subcaption{Learning (399 demos per method).}\label{tab:synthesis_learning}
\end{minipage}
\caption{Synthesis efficiency and downstream learning on AppWorld. (a) Recorded tokens include rejected candidates; APIGen-MT includes supplementary verification. (b) APIGen-MT is expanded separately to match demonstration counts; SFT token budgets and update counts, and subsequent EGPO tasks and references, are matched.}
\label{tab:synthesis_comparison}
\end{table}

\needroom{1.95in}
\begin{wrapfigure}{r}{0.34\linewidth}
\centering
\includegraphics[width=\linewidth]{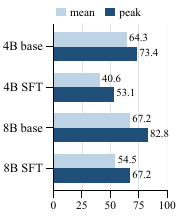}
\captionsetup{hypcap=false,skip=2pt,font=small,justification=raggedright,singlelinecheck=false}
\caption{GRPO all-failure groups (\%). Base: no SFT.}
\label{fig:advantage_vanishing}
\end{wrapfigure}
\paragraph{SFT improves policy initialization and reduces all-failure groups.}
\label{subsec:advantage_vanishing}
While SFT improves initial task success on both benchmarks (Table~\ref{tab:main_results}), its role extends beyond improving the starting policy. On AppWorld, SFT reduces the mean fraction of all-failure groups during GRPO training from approximately 64\% to 41\% for Qwen3-4B, with a similar reduction for Qwen3-8B (Figure~\ref{fig:advantage_vanishing}). Under binary rewards, these groups yield zero outcome advantages. The fraction of tokens with nonzero advantages for 4B also rises from 29.2\% to 52.5\% (Figure~\ref{fig:training_diagnostics}a), directly showing improved signal availability. SFT increases the availability of informative outcome advantages, while EGPO refines their \mbox{allocation across actions.}

\paragraph{EGPO outperforms RL baselines across backbones and benchmarks.}
On Qwen3-4B, EGPO achieves the highest avg@4 and best@4 among the evaluated RL methods on both benchmarks, improving avg@4 over vanilla GRPO by 2.53 and 7.38 percentage points on AppWorld and BFCL, respectively (Table~\ref{tab:main_results}). Compared with fine-grained credit assignment methods, EGPO improves avg@4 over GiGPO by 2.83 and 1.07 percentage points on AppWorld and BFCL, respectively, and over SALT by 8.18 and 3.63 points. These comparisons support execution-grounded feedback as an effective alternative to fine-grained credit assignment derived from rollout structure. EGPO also reaches a higher development-set peak than vanilla GRPO (Figure~\ref{fig:coverage}c), and the improvements over GRPO extend to Qwen3-8B.

\begin{wraptable}{r}{0.45\linewidth}
\centering\small
\setlength{\tabcolsep}{4pt}
\begingroup\color[RGB]{0,0,0}
\begin{tabular}{@{}lrr@{}}
\toprule
\textbf{Training stage} & \textbf{avg@4} & \textbf{best@4} \\
\midrule
Data Synthesis + SFT & 55.21 & 80.95 \\
\quad + Vanilla GRPO & 75.15 & 91.67 \\
\quad + EGPO (Ours) & \textbf{80.36} & \textbf{92.26} \\
\bottomrule
\end{tabular}
\endgroup
\captionsetup{font=small,skip=4pt}
\caption{Qwen3.5-9B on AppWorld test-normal.}
\label{tab:9b_appworld}
\end{wraptable}
Notably, EGPO remains effective when the initial policy is considerably stronger. With Qwen3.5-9B, EGPO achieves 80.36\% avg@4 on AppWorld, outperforming vanilla GRPO by 5.21 percentage points (Table~\ref{tab:9b_appworld}). The improvement in avg@4 is substantially larger than that in best@4, which already exceeds 90\% under GRPO. Thus, in this setting, the benefit is reflected more in the frequency of successful rollouts than in the net coverage of tasks solved at least once. Together, these results suggest that execution-grounded credit assignment remains useful even when the policy can already solve most tasks within a few attempts.

\subsection{Ablation Studies}

\begin{table}[!t]
\centering\small
\setlength{\tabcolsep}{3pt}
\begin{minipage}[t]{0.485\textwidth}
\centering
\begin{tabular}{@{}p{0.60\linewidth}rr@{}}
\toprule
\textbf{Configuration} & \textbf{avg@4} & \textbf{best@4} \\
\midrule
SFT + Vanilla GRPO & 49.7 & 70.8 \\
\midrule
\quad + Action Scoring & 50.1 & 72.0 \\
\quad + Scarcity Weighting & 51.9 & 73.2 \\
\quad + Multiplicative Reweighting & \textbf{55.2} & \textbf{77.4} \\
\bottomrule
\end{tabular}
\subcaption{Component additions}\label{tab:ablation_build}
\end{minipage}\hfill
\begin{minipage}[t]{0.485\textwidth}
\centering
\begin{tabular}{@{}p{0.60\linewidth}rr@{}}
\toprule
\textbf{Configuration} & \textbf{avg@4} & \textbf{best@4} \\
\midrule
Full EGPO & \textbf{55.2} & \textbf{77.4} \\
\midrule
\quad $-$ API-hit term & \NOAPI & \NOAPIB \\
\quad $-$ Format penalty & \NOFMT & \NOFMTB \\
\quad $-$ Hallucination penalty & \NOHALLU & \NOHALLUB \\
\bottomrule
\end{tabular}
\subcaption{Action-score removals}\label{tab:ablation_loo}
\end{minipage}
\caption{Ablations on AppWorld with Qwen3-4B and a shared SFT initialization. (a) Sequential addition of EGPO components, starting with fixed-additive action scoring. (b) Removal of individual action-score terms from full EGPO.}
\label{tab:ablation}
\end{table}

\paragraph{Scarcity weighting complements action scoring.}
We conduct a separate component study on AppWorld using a shared Qwen3-4B SFT initialization to examine the contribution of each EGPO component (Table~\ref{tab:ablation}). Directly adding centered action scores to the outcome advantage improves avg@4 over vanilla GRPO by only 0.4 percentage points, whereas weighting reference matches by their within-group scarcity yields a further 1.8-point gain. This suggests that the utility of action feedback depends not only on identifying task-relevant operations but also on distinguishing their relative importance within the rollout group. To isolate the contribution of scarcity weighting under multiplicative reweighting, we additionally compare EGPO with and without scarcity at the same training update (Table~\ref{tab:main_controls}). \mbox{Scarcity weighting improves avg@4} by 2.98 percentage points at update~60, demonstrating its complementary value under both additive and multiplicative reweighting.

\begin{wraptable}{r}{.46\linewidth}
\centering\small
\setlength{\tabcolsep}{3pt}
\begin{tabular}{@{}lrr@{}}
\toprule
\textbf{Configuration} & \textbf{avg@4} & \textbf{best@4} \\
\midrule
\multicolumn{3}{l}{\textit{Fixed addition}} \\
\quad $\lambda=0$ (GRPO) & 53.72 & 75.00 \\
\quad $\lambda=0.06$ & 52.53 & 73.21 \\
\quad $\lambda=0.2$ & 53.42 & 72.62 \\
\quad $\lambda=0.4$ & 49.11 & 70.83 \\
\quad $\lambda=0.6$ & 51.93 & 73.21 \\
\midrule
\multicolumn{3}{l}{\textit{Multiplicative-only (no scarcity)}} \\
$\alpha=0.6$ & 54.17 & 75.00 \\
\midrule
\multicolumn{3}{l}{\textit{Scarcity at update 60}} \\
EGPO without scarcity & 53.27 & 73.81 \\
Full EGPO & \textbf{56.25} & \textbf{77.38} \\
\bottomrule
\end{tabular}
\captionsetup{font=small,skip=4pt}
\caption{AppWorld controls (Qwen3-4B): additive sweep, multiplicative-only control, and a separate scarcity comparison at update~60.}
\label{tab:main_controls}\label{tab:additional_controls}
\end{wraptable}
\paragraph{Multiplicative reweighting makes better use of action scores.}
With the action-scoring and scarcity mechanisms fixed in the component study, replacing fixed addition with multiplicative reweighting improves avg@4 and best@4 by 3.3 and 4.2 percentage points, respectively (Table~\ref{tab:ablation}a). The additional coefficient sweep further supports this design: multiplicative reweighting without scarcity weighting achieves 54.17\% avg@4, compared with 53.42\% for the best nonzero fixed-additive configuration and 53.72\% for GRPO, while retaining GRPO's best@4 of 75.00\% (Table~\ref{tab:main_controls}). Together, these results support scaling action-level feedback with the magnitude of the outcome advantage, with further gains obtained through scarcity weighting.\looseness=-1\relax\par

\paragraph{Action-score terms serve distinct roles.}
Removing any of the three scoring terms degrades performance (Table~\ref{tab:ablation}b), but their effects differ across evaluation metrics. Removing the API-hit term reduces best@4 by 4.8 percentage points while decreasing avg@4 by only 0.4 points, suggesting that reference matching contributes more to the coverage of tasks solved within multiple attempts than to average rollout success. In contrast, removing the format and hallucination penalties reduces avg@4 by 2.1 and 2.5 points, respectively, with both removals also impairing best@4. These complementary effects highlight the importance of providing positive evidence of task relevance while discouraging invalid and degenerate interactions, rather than relying on reference matching alone.

\WFclear

\subsection{Analysis}
\label{subsec:analysis}

\begin{wraptable}{r}{0.54\linewidth}
\centering\small
\setlength{\tabcolsep}{3pt}
\begin{tabular}{@{}lccc@{}}
\toprule
\textbf{Metric} & \textbf{GRPO} & \textbf{+Scoring} & \textbf{EGPO} \\
\midrule
All-zero group ratio & 41\% & 16\% & 16\% \\
Reference-API hit coverage & -- & 44\% & 66\% \\
Advantage sign flips & -- & 11.9\% & $\approx$0\% \\
Redundant-loop rate & 10.2\% & 8.1\% & 6.4\% \\
\bottomrule
\end{tabular}
\captionsetup{font=small,skip=4pt}\caption{AppWorld component-study diagnostics (4B). +Scoring: fixed addition. Group ratio and coverage are final-batch values; loop rate is measured at the end of training and sign flips over the full run.}
\label{tab:behavior}
\end{wraptable}

\paragraph{Signal availability and credit allocation are complementary.}
During EGPO training, the fraction of tokens with nonzero advantages rises from 34.5\% to 55.7\% (Figure~\ref{fig:coverage}b). Despite reaching the same final-batch all-zero outcome-advantage ratio of 16\%, EGPO achieves 5.1 points higher avg@4 than additive scoring, suggesting that credit allocation also matters for policy learning. EGPO leaves zero outcome advantages unchanged, refining credit allocation only when informative advantages are available.\looseness=-1\relax\par

\paragraph{Outcome-conditioned reweighting maintains empirical sign consistency.}
With fixed-additive action scoring, 11.9\% of action advantages disagree in sign with their outcome advantage, rising to 18.6\% on failed trajectories; EGPO exhibits a near-zero sign-flip rate (Table~\ref{tab:behavior}). At $\alpha=0.6$, the sufficient condition holds at the 99th percentile of the centered-score radius, but not at its maximum (Appendix~\ref{app:theory:preserve}). In the composed playlist-review task (Appendix~\ref{app:case_study}), a failed rollout reviews four of six eligible playlists. EGPO attenuates the negative advantage of its valid review action from $-0.75$ to $-0.58$, while amplifying that of a successful rollout from $+0.25$ to $+0.32$. This illustrates differentiated credit for useful operations while retaining the terminal outcome signal.

\paragraph{EGPO promotes task-relevant API use.}
Compared with vanilla GRPO, EGPO increases state-changing calls per trajectory from 2.44 to 2.87 in mid-training rollouts, while visited-API coverage remains comparable (Table~\ref{tab:rollout_behavior}). EGPO also makes more specification queries at this stage. At the end of training, EGPO reduces the redundant-loop rate from 10.2\% to 6.4\% relative to GRPO and increases reference-API hit coverage from 44\% under additive action scoring to 66\% (Table~\ref{tab:behavior}). Together, these observations suggest that execution-grounded credit assignment encourages more task-relevant interactions with the available APIs.

\paragraph{The benefits of execution feedback vary across applications.}
EGPO improves avg@4 on five of eight applications, with gains of 12.0, 8.3, 7.9, and 7.2 percentage points on file-system, Gmail, Venmo, and Spotify tasks, respectively (Table~\ref{tab:per_app}). The improvement extends to multi-app tasks (+1.6 points), while performance on Simple Note decreases by 9.4 points. Repetitive query loops account for 86.8\% of the remaining unsolved tasks (Appendix~\ref{app:failure_taxonomy}), highlighting the difficulty of recovering from unproductive interactions. Among 100 sampled successful training trajectories, three directory-compression solutions use APIs outside the reference set and still receive successful outcome rewards (Appendix~\ref{app:alternative_paths}).

\paragraph{Execution-grounded scoring incurs little additional training overhead.}
Both vanilla GRPO and EGPO take approximately 39 hours for 60 AppWorld RL updates on eight A800 GPUs (Appendix~\ref{app:compute}). Deterministic scoring adds little overhead relative to rollout generation and policy optimization; data synthesis costs are separate.

\FloatBarrier

\section{Related Work}

\paragraph{Tool-use data synthesis.}
Toucan constructs and verifies tool-use data from MCP specifications~\citep{toucan}, while APIGen-MT uses verified blueprints to guide simulated multi-turn interactions~\citep{apigen_mt}. Other work generates trajectories through execution or teacher models~(\citealp{agentskiller,funreason_mt}; cf.\ \citealp{gao2026selfevoskill}) and uses tool documentation for tool construction and data generation~\citep{latm,doc2agent,toolfactory}. Exploration-based approaches discover tasks through environment interaction~\citep{voyager,tool_r0,webrl}; AgentEvolver and CoEvolve couple policy learning with task or data evolution~\citep{agentevolver,coevolve}. Our approach selects target API combinations before task construction, grounds tasks in existing entities, and derives both SFT demonstrations and verified RL references.

\paragraph{Credit assignment in reinforcement learning.}
RL advances tool reasoning and long-horizon interaction~\citep{retool,loop}. GRPO, DAPO, and GSPO use trajectory-level advantages~\citep{grpo,dapo,gspo,gao2026divagrpo}. ToolRL studies reward granularity~\citep{toolrl}, while process reward models use learned evaluators for intermediate supervision~\citep{prm_lets_verify}. GiGPO derives local credit from returns at recurrent anchor states~\citep{gigpo}, SALT uses trajectory graphs~\citep{salt}, and ARPO introduces comparisons through entropy-guided branching~\citep{arpo}. EGPO derives action-level credit from verified references and deterministic execution feedback, providing an execution-grounded alternative to learned evaluators~\citep[cf.][]{gao2025generativeghost} and rollout-structure-based credit estimation. It further incorporates these signals through outcome-conditioned reweighting to redistribute the trajectory-level advantage across actions.

\section{Conclusion}

AnyTool-Agent adapts tool-using agents to data-scarce API ecosystems through two complementary stages. API-Guided Compositional Synthesis improves API coverage and yields demonstrations with greater downstream training value under matched SFT budgets. EGPO redistributes outcome advantages across actions through multiplicative reweighting without additional model inference during RL. On AppWorld and BFCL, EGPO improves avg@4 over vanilla GRPO by 2.53--7.38 percentage points. These results highlight the complementary roles of obtaining informative outcome advantages and allocating them across actions.

\clearpage

\flushbottom
\setlength{\parfillskip}{0pt plus 1fil}
\subsection*{AI use statement}
We used generative AI tools for language polishing and assistance with experimental implementation, including code completion and debugging. The authors reviewed the AI-assisted text and code and take responsibility for the final manuscript and reported results.

\bibliography{custom}

@inproceedings{react,
  title={{ReAct}: Synergizing Reasoning and Acting in Language Models},
  author={Yao, Shunyu and Zhao, Jeffrey and Yu, Dian and Du, Nan and Shafran, Izhak and Narasimhan, Karthik and Cao, Yuan},
  booktitle={International Conference on Learning Representations},
  year={2023}
}

@inproceedings{toolformer,
  title={Toolformer: Language Models Can Teach Themselves to Use Tools},
  author={Schick, Timo and Dwivedi-Yu, Jane and Dess{\`i}, Roberto and Raileanu, Roberta and Lomeli, Maria and Hambro, Eric and Zettlemoyer, Luke and Cancedda, Nicola and Scialom, Thomas},
  booktitle={Advances in Neural Information Processing Systems},
  volume={36},
  year={2023}
}

@inproceedings{toolllm,
  title={{ToolLLM}: Facilitating Large Language Models to Master 16000+ Real-world {APIs}},
  author={Qin, Yujia and Liang, Shihao and Ye, Yining and Zhu, Kunlun and Yan, Lan and Lu, Yaxi and Lin, Yankai and Cong, Xin and Tang, Xiangru and Qian, Bill and Zhao, Sihan and Hong, Lauren and Tian, Runchu and Xie, Ruobing and Zhou, Jie and Gerstein, Mark and Li, Dahai and Liu, Zhiyuan and Sun, Maosong},
  booktitle={International Conference on Learning Representations},
  year={2024}
}

@inproceedings{gorilla,
  title={Gorilla: Large Language Model Connected with Massive {APIs}},
  author={Patil, Shishir G and Zhang, Tianjun and Wang, Xin and Gonzalez, Joseph E},
  booktitle={Advances in Neural Information Processing Systems},
  volume={37},
  year={2024}
}

@inproceedings{anytool,
  title={{AnyTool}: Self-Reflective, Hierarchical Agents for Large-Scale {API} Calls},
  author={Du, Yu and Wei, Fangyun and Zhang, Hongyang},
  booktitle={Proceedings of the 41st International Conference on Machine Learning},
  volume={235},
  pages={11812--11829},
  year={2024}
}

@article{tool_r0,
  title={Tool-{R0}: Self-Evolving {LLM} Agents for Tool-Learning from Zero Data},
  author={Acikgoz, Emre Can and Qian, Cheng and H{\"u}botter, Jonas and Ji, Heng and Hakkani-T{\"u}r, Dilek and T{\"u}r, Gokhan},
  journal={arXiv preprint arXiv:2602.21320},
  year={2026}
}

@article{toucan,
  title={{TOUCAN}: Synthesizing 1.5{M} Tool-Agentic Data from Real-World {MCP} Environments},
  author={Xu, Zhangchen and Soria, Adriana Meza and Tan, Shawn and Roy, Anurag and Agrawal, Ashish Sunil and Poovendran, Radha and Panda, Rameswar},
  journal={arXiv preprint arXiv:2510.01179},
  year={2025}
}

@article{dapo,
  title={{DAPO}: An Open-Source {LLM} Reinforcement Learning System at Scale},
  author={Yu, Qiying and Zhang, Zheng and Zhu, Ruofei and Yuan, Yufeng and Zuo, Xiaochen and Yue, Yu and Dai, Weinan and Fan, Tiantian and Liu, Gaohong and Liu, Lingjun and Liu, Xin and Lin, Haibin and Lin, Zhiqi and Ma, Bole and Sheng, Guangming and Tong, Yuxuan and Zhang, Chi and Zhang, Mofan and Zhang, Wang and Zhu, Hang and Zhu, Jinhua and others},
  journal={arXiv preprint arXiv:2503.14476},
  year={2025}
}

@article{gspo,
  title={Group Sequence Policy Optimization},
  author={Zheng, Chujie and Liu, Shixuan and Li, Mingze and Chen, Xiong-Hui and Yu, Bowen and Gao, Chang and Dang, Kai and Liu, Yuqiong and Men, Rui and Yang, An and Zhou, Jingren and Lin, Junyang},
  journal={arXiv preprint arXiv:2507.18071},
  year={2025}
}

@article{toolrl,
  title={{ToolRL}: Reward is All Tool Learning Needs},
  author={Qian, Cheng and Acikgoz, Emre Can and He, Qi and Wang, Hongru and Chen, Xiusi and Hakkani-T{\"u}r, Dilek and Tur, Gokhan and Ji, Heng},
  journal={arXiv preprint arXiv:2504.13958},
  year={2025}
}

@inproceedings{latm,
  title={Large Language Models as Tool Makers},
  author={Cai, Tianle and Wang, Xuezhi and Ma, Tengyu and Chen, Xinyun and Zhou, Denny},
  booktitle={International Conference on Learning Representations},
  year={2024}
}

@article{doc2agent,
  title={{Doc2Agent}: Scalable Generation of Tool-Using Agents from {API} Documentation},
  author={Ni, Xinyi and Jian, Haonan and Wang, Qiuyang and Shah, Vedanshi Chetan and Hong, Pengyu},
  journal={arXiv preprint arXiv:2506.19998},
  year={2025}
}

@article{toolfactory,
  title={{ToolFactory}: Automating Tool Generation by Leveraging {LLM} to Understand {REST} {API} Documentations},
  author={Ni, Xinyi and Wang, Qiuyang and Zhang, Yukun and Hong, Pengyu},
  journal={arXiv preprint arXiv:2501.16945},
  year={2025}
}

@article{agentskiller,
  title={{AgentSkiller}: Scaling Generalist Agent Intelligence through Semantically Integrated Cross-Domain Data Synthesis},
  author={Sun, Zexu and Ji, Bokai and Cai, Hengyi and Wang, Shuaiqiang and Wang, Lei and Li, Guangxia and Chen, Xu},
  journal={arXiv preprint arXiv:2602.09372},
  year={2026}
}

@article{retool,
  title={{ReTool}: Reinforcement Learning for Strategic Tool Use in {LLMs}},
  author={Feng, Jiazhan and Huang, Shijue and Qu, Xingwei and Zhang, Ge and Qin, Yujia and Zhong, Baoquan and Jiang, Chengquan and Chi, Jinxin and Zhong, Wanjun},
  journal={arXiv preprint arXiv:2504.11536},
  year={2025}
}

@article{agentevolver,
  title={{AgentEvolver}: Towards Efficient Self-Evolving Agent System},
  author={Zhai, Yunpeng and Tao, Shuchang and Chen, Cheng and Zou, Anni and Chen, Ziqian and Fu, Qingxu and Mai, Shinji and Yu, Li and Deng, Jiaji and Cao, Zouying and Liu, Zhaoyang and Ding, Bolin and Zhou, Jingren},
  journal={arXiv preprint arXiv:2511.10395},
  year={2025}
}

@article{apigen_mt,
  title={{APIGen-MT}: Agentic Pipeline for Multi-Turn Data Generation via Simulated Agent-Human Interplay},
  author={Prabhakar, Akshara and Liu, Zuxin and Zhu, Ming and Zhang, Jianguo and Awalgaonkar, Tulika and Wang, Shiyu and Liu, Zhiwei and Chen, Haolin and Hoang, Thai and Niebles, Juan Carlos and Heinecke, Shelby and Yao, Weiran and Wang, Huan and Savarese, Silvio and Xiong, Caiming},
  journal={arXiv preprint arXiv:2504.03601},
  year={2025}
}

@inproceedings{arpo,
  title={Agentic Reinforced Policy Optimization},
  author={Dong, Guanting and Mao, Hangyu and Ma, Kai and Bao, Licheng and Chen, Yifei and Wang, Zhongyuan and Chen, Zhongxia and Du, Jiazhen and Wang, Huiyang and Zhang, Fuzheng and Zhou, Guorui and Zhu, Yutao and Wen, Ji-Rong and Dou, Zhicheng},
  booktitle={International Conference on Learning Representations},
  year={2026}
}

@inproceedings{salt,
  title={{SALT}: Step-level Advantage Assignment for Long-horizon Agents via Trajectory Graph},
  author={Li, Jiazheng and Wang, Yawei and Yan, David and Tian, Yijun and Xu, Zhichao and Song, Huan and Xu, Panpan and Cheong, Lin Lee},
  booktitle={Findings of the Association for Computational Linguistics: EACL},
  year={2026},
  note={arXiv:2510.20022}
}

@inproceedings{appworld,
  title={{AppWorld}: A Controllable World of Apps and People for Benchmarking Interactive Coding Agents},
  author={Trivedi, Harsh and Khot, Tushar and Hartmann, Mareike and Manku, Ruskin and Dong, Vinty and Li, Edward and Gupta, Shashank and Sabharwal, Ashish and Balasubramanian, Niranjan},
  booktitle={Proceedings of the 62nd Annual Meeting of the Association for Computational Linguistics},
  year={2024}
}

@inproceedings{bfcl,
  title={The {Berkeley} Function Calling Leaderboard ({BFCL}): From Tool Use to Agentic Evaluation of Large Language Models},
  author={Patil, Shishir G and Mao, Huanzhi and Yan, Fanjia and Ji, Charlie Cheng-Jie and Suresh, Vishnu and Stoica, Ion and Gonzalez, Joseph E},
  booktitle={Proceedings of the 42nd International Conference on Machine Learning},
  volume={267},
  pages={48371--48392},
  year={2025}
}

@article{grpo,
  title={{DeepSeekMath}: Pushing the Limits of Mathematical Reasoning in Open Language Models},
  author={Shao, Zhihong and Wang, Peiyi and Zhu, Qihao and Xu, Runxin and Song, Junxiao and Bi, Xiao and Zhang, Haowei and Zhang, Mingchuan and Li, Y.K. and Wu, Y. and Guo, Daya},
  journal={arXiv preprint arXiv:2402.03300},
  year={2024}
}

@inproceedings{verl,
  title={{HybridFlow}: A Flexible and Efficient {RLHF} Framework},
  author={Sheng, Guangming and Zhang, Chi and Ye, Zilingfeng and Wu, Xibin and Zhang, Wang and Zhang, Ru and Peng, Yanghua and Lin, Haibin and Wu, Chuan},
  booktitle={Proceedings of the Twentieth European Conference on Computer Systems (EuroSys)},
  year={2025},
  note={arXiv:2409.19256}
}

@article{loop,
  title={Reinforcement Learning for Long-Horizon Interactive {LLM} Agents},
  author={Chen, Kevin and Cusumano-Towner, Marco and Huval, Brody and Petrenko, Aleksei and Hamburger, Jackson and Koltun, Vladlen and Kr{\"a}henb{\"u}hl, Philipp},
  journal={arXiv preprint arXiv:2502.01600},
  year={2025}
}

@inproceedings{coevolve,
  title={{CoEvolve}: Training {LLM} Agents via Agent-Data Mutual Evolution},
  author={Yang, Shidong and Ma, Ziyu and Huang, Tongwen and Hu, Yiming and Wang, Yong and Chu, Xiangxiang},
  booktitle={Proceedings of the 64th Annual Meeting of the Association for Computational Linguistics},
  year={2026},
  note={arXiv:2604.15840}
}

@article{qwen3,
  title={Qwen3 Technical Report},
  author={Yang, An and Li, Anfeng and Yang, Baosong and Zhang, Beichen and Hui, Binyuan and Zheng, Bo and others},
  journal={arXiv preprint arXiv:2505.09388},
  year={2025}
}

@article{funreason_mt,
  title={From Failure to Mastery: Generating Hard Samples for Tool-use Agents},
  author={Hao, Bingguang and Xu, Zengzhuang and Wen, Yuntao and Xu, Xinyi and Liu, Yang and Zhao, Tong and Wang, Maolin and Chen, Long and Wang, Dong and Chen, Yicheng and Peng, Cunyin and Zhao, Xiangyu and Zhuang, Chenyi and Zhang, Ji},
  journal={arXiv preprint arXiv:2601.01498},
  year={2026}
}

@article{deepagent,
  title={DeepAgent: A General Reasoning Agent with Scalable Toolsets},
  author={Li, Xiaoxi and Jiao, Wenxiang and Jin, Jiarui and Dong, Guanting and Jin, Jiajie and Wang, Yinuo and Wang, Hao and Zhu, Yutao and Wen, Ji-Rong and Lu, Yuan and Dou, Zhicheng},
  journal={arXiv preprint arXiv:2510.21618},
  year={2025}
}

@inproceedings{trm,
  title={Empowering {LLM} Tool Invocation with Tool-call Reward Model},
  author={Ma, Da and Yang, Ziyue and Xu, Hongshen and Fang, Haotian and Yu, Kai and Chen, Lu},
  booktitle={International Conference on Learning Representations},
  year={2026}
}

@article{tamingjudge,
  title={Voting with the Graph: Stable {RLAIF} via Topological Consistency Maximization},
  author={Liu, Boyin and Zhang, Zhuo and Huang, Sen and Xie, Lipeng and Fu, Qingxu and Chen, Haoran and Yu, Li and Hu, Tianyi and Liu, Zhaoyang and Ding, Bolin and Zhao, Dongbin},
  journal={arXiv preprint arXiv:2510.15514},
  year={2025}
}

@inproceedings{prm_lets_verify,
  title={Let's Verify Step by Step},
  author={Lightman, Hunter and Kosaraju, Vineet and Burda, Yura and Edwards, Harri and Baker, Bowen and Lee, Teddy and Leike, Jan and Schulman, John and Sutskever, Ilya and Cobbe, Karl},
  booktitle={International Conference on Learning Representations},
  year={2024}
}

@article{voyager,
  title={{VOYAGER}: An Open-Ended Embodied Agent with Large Language Models},
  author={Wang, Guanzhi and Xie, Yuqi and Jiang, Yunfan and Mandlekar, Ajay and Xiao, Chaowei and Zhu, Yuke and Fan, Linxi and Anandkumar, Anima},
  journal={Transactions on Machine Learning Research},
  year={2024}
}

@inproceedings{gigpo,
  title={Group-in-Group Policy Optimization for {LLM} Agent Training},
  author={Feng, Lang and Xue, Zhenghai and Liu, Tingcong and An, Bo},
  booktitle={Advances in Neural Information Processing Systems},
  year={2025},
  note={arXiv:2505.10978}
}

@inproceedings{webrl,
  title={{WebRL}: Training {LLM} Web Agents via Self-Evolving Online Curriculum Reinforcement Learning},
  author={Qi, Zehan and Liu, Xiao and Iong, Iat Long and Lai, Hanyu and Sun, Xueqiao and Sun, Jiadai and Yang, Xinyue and Yang, Yu and Yao, Shuntian and Xu, Wei and Tang, Jie and Dong, Yuxiao},
  booktitle={International Conference on Learning Representations},
  year={2025}
}

@inproceedings{gao2026divagrpo,
  title     = {{DIVA-GRPO}: Enhancing Multimodal Reasoning through Difficulty-Adaptive Variant Advantage},
  author    = {Gao, Haowen and Zhang, Zhenyu and Pang, Liang and Guo, Fangda and Dou, Hongjian and Lv, Guannan and Liu, Shaoguo and Gao, Tingting and Shen, Huawei and Cheng, Xueqi},
  booktitle = {The Fourteenth International Conference on Learning Representations},
  year      = {2026},
  url       = {https://proceedings.iclr.cc/paper_files/paper/2026/hash/3adaa3ccd68cf934455f871f95cc95de-Abstract-Conference.html}
}

@inproceedings{gao2025generativeghost,
  title     = {Generative Ghost: Investigating Ranking Bias Hidden in {AI}-Generated Videos},
  author    = {Gao, Haowen and Pang, Liang and Xu, Shicheng and Qu, Leigang and Chua, Tat-Seng and Shen, Huawei and Cheng, Xueqi},
  booktitle = {Proceedings of the 33rd ACM International Conference on Multimedia},
  publisher = {Association for Computing Machinery},
  year      = {2025},
  doi       = {10.1145/3746027.3754815}
}

@article{gao2026selfevoskill,
  title   = {{SelfEvoSkill}: Paired Execution Audits for Skill Revision without External Outcome Supervision},
  author  = {Gao, Haowen and Chen, Haoran and Wang, Can and Guo, Shasha and Pang, Liang and Liu, Zhaoyang and Shen, Huawei and Cheng, Xueqi},
  journal = {arXiv preprint arXiv:2606.14239},
  year    = {2026}
}
\bibliographystyle{iclr2027_conference}

\appendix
\clearpage
\onecolumn
\raggedbottom
\begin{center}
{\Large\bfseries Appendix Contents}
\end{center}
\vspace{1.1em}
\begingroup
\setlength{\parindent}{0pt}
\setlength{\parskip}{0pt}
\newcommand{\appcontentssection}[1]{%
  \par\addvspace{10pt}%
  \noindent{\fontsize{12}{16}\selectfont\bfseries
  \hyperref[#1]{\makebox[2.5em][l]{\ref*{#1}.}\nameref*{#1}}\nobreak\dotfill\hyperref[#1]{\pageref*{#1}}\par}%
  \vspace{3pt}%
}
\newcommand{\appcontentssubsection}[1]{%
  \noindent\hspace*{1.5em}{\fontsize{11}{17}\selectfont
  \hyperref[#1]{\makebox[2.6em][l]{\ref*{#1}}\nameref*{#1}}\nobreak\dotfill\hyperref[#1]{\pageref*{#1}}\par}%
}
\appcontentssection{app:impl_details}
\appcontentssubsection{app:hyperparameters}
\appcontentssubsection{app:reward_details}
\appcontentssubsection{app:aggregation_order}
\appcontentssubsection{app:baseline_adaptations}
\appcontentssubsection{app:compute}
\appcontentssubsection{app:prompts}
\appcontentssection{app:data_benchmarks}
\appcontentssubsection{app:data_pipeline}
\appcontentssubsection{app:ref_traj}
\appcontentssubsection{app:dataset}
\appcontentssubsection{app:synthesis_protocol}
\appcontentssection{app:behavioral}
\appcontentssubsection{app:rollouts}
\appcontentssubsection{app:per_app}
\appcontentssubsection{app:case_study}
\appcontentssubsection{app:failure_taxonomy}
\appcontentssubsection{app:alternative_paths}
\appcontentssection{app:theory}
\appcontentssubsection{app:theory:desert}
\appcontentssubsection{app:theory:preserve}
\appcontentssubsection{app:theory:additive}
\par\addvspace{10pt}\noindent{\fontsize{12}{16}\selectfont\bfseries\hyperref[app:broader_impact]{\nameref*{app:broader_impact}}\nobreak\dotfill\hyperref[app:broader_impact]{\pageref*{app:broader_impact}}\par}
\endgroup
\clearpage
\suppressfloats[t]
\section{Implementation and Reproducibility}
\label{app:impl_details}

\subsection{Training Configuration}
\label{app:hyperparameters}
Table~\ref{tab:hyperparameters} specifies the original 4B/8B training configurations. Component-study variants share the SFT initialization and differ in the named component. The Qwen3.5-9B GRPO and EGPO comparisons likewise use the same SFT initialization, RL task pool, rollout settings, and evaluation protocol.

\begin{table}[t]
\centering\small
\setlength{\tabcolsep}{3pt}
\begin{minipage}[t]{0.49\linewidth}
\centering
\begin{tabular}{@{}lr@{}}
\toprule
\textbf{Parameter} & \textbf{Value} \\
\midrule
\multicolumn{2}{l}{\textit{RL training}} \\
Algorithm & GRPO \\
Normalization & Mean-only \\
Group size $N$ & 8 \\
Train batch size & 64 \\
Learning rate & $5\times10^{-7}$ \\
KL penalty $\beta$ & 0.01 \\
KL loss type & Forward KL \\
Validation frequency & Every 5 steps \\
Validation samples & 4 \\
Gradient clipping & 5.0 \\
PPO clip ratios ($\varepsilon_{-}/\varepsilon_{+}$) & 0.2 / 0.3 \\
\midrule
\multicolumn{2}{l}{\textit{EGPO}} \\
Reweighting strength $\alpha$ & 0.6 \\
Scarcity cap $\kappa$ & 5.0 \\
Additive coefficient $\lambda$ & 0.6 \\
Score weights ($w_{\rm api},w_{\rm hal},w_{\rm fmt}$) & 1.0 each \\
\bottomrule
\end{tabular}
\end{minipage}\hfill
\begin{minipage}[t]{0.49\linewidth}
\centering
\begin{tabular}{@{}lr@{}}
\toprule
\textbf{Parameter} & \textbf{Value} \\
\midrule
\multicolumn{2}{l}{\textit{Rollout}} \\
Temperature & 0.7 \\
Max prompt length & 4096 \\
Max response length & 20480 \\
Max model length & 32768 \\
Tensor parallelism & 2 \\
GPU memory utilization & 0.6 \\
Max environment workers & 64 \\
\midrule
\multicolumn{2}{l}{\textit{SFT}} \\
Epochs & 5 \\
Training samples & 1{,}868 \\
\midrule
\multicolumn{2}{l}{\textit{Infrastructure}} \\
GPUs & 8$\times$ A800 \\
Framework & veRL + vLLM \\
FSDP optimizer offload & Enabled \\
Gradient checkpointing & Enabled \\
\bottomrule
\end{tabular}
\end{minipage}
\caption{Training and rollout configuration of the original 4B/8B experiments.}
\label{tab:hyperparameters}
\end{table}

\subsection{Action Scoring Rules}
\label{app:reward_details}
Table~\ref{tab:action_scores} specifies the deterministic scoring values in Eq.~(1). Reference matching, execution-validity adjustments, and terminal credit share a call-credit accumulator (Appendix~\ref{app:aggregation_order}).

\begin{table}[t]
\centering
\small
\begin{tabular}{@{}lr@{}}
\toprule
\textbf{Signal} & \textbf{Score} \\
\midrule
First hit, write API & $+1.0$ \\
First hit, read API & $+0.8$ \\
First hit, specification-query API & $+0.5$ \\
Repeat hit, changed arguments and substantively changed observation & $\times 0.8$ \\
Repeat hit, otherwise & $0$ \\
$\geq 3$ consecutive same-API calls or empty steps & $-2$ \\
Error on a reference API & $-1.0$ \\
Call to an API absent from the toolset & $-1.0$ (raises an error) \\
Format violation & $-2$ \\
Terminal: successful submission ($R=1$) & $+1.0$ \\
Terminal: failed submission ($R=0$) & $-1.0$ \\
Terminal: failed submission within $\leq 5$ steps ($R=0$) & $-1.5$ \\
\bottomrule
\end{tabular}
\caption{Deterministic action-score signals and the values used in the main experiments. Scores are combined before clipping and centering.}
\label{tab:action_scores}
\end{table}

\paragraph{Reference matching and execution validity.}
Each action is matched against the expanded reference set $\tilde{\mathcal A}_{\mathrm{GT}}$ (Appendix~\ref{app:ref_traj}). A first hit receives the API-type score; a repeated hit receives $0.8$ times that score only when its arguments differ and its observation changes substantively. Valid non-reference calls receive no match credit. An error on a reference API or a call to an unavailable API incurs a penalty. Three or more consecutive calls to the same API, or three or more empty steps, trigger the degenerate-loop penalty. Actions without exactly one valid API-call block incur a format penalty.

\paragraph{Terminal credit.}
The \texttt{complete\_task} action triggers binary outcome evaluation using the native evaluator for official tasks or frozen state and answer checks for synthesized tasks. It carries no base reference-hit credit. The submission receives $+1.0$ for success or $-1.0$ for failure, with the failure penalty increased to $-1.5$ for submission within five steps.

\subsection{Action Aggregation and Scoring Order}
\label{app:aggregation_order}
Let $s_{t,j}$ denote the credit of call $j$ in action $t$, and let $H_t$ contain reference APIs first hit in that action. For normal calls, the aggregation is
\begin{equation}
q_t=\max\!\left(0,\max_j s_{t,j}\right),\qquad
m_t=\begin{cases}\max_{c\in H_t}\omega_c,&H_t\ne\varnothing,\\1,&H_t=\varnothing,\end{cases}
\qquad r_{\mathrm{api}}^{(t)}=m_tq_t.
\label{eq:action_aggregation}
\end{equation}
An action without API calls starts with $q_t=0$. Execution errors and completion outcomes adjust or override the running credit; repetition and format penalties are subsequently incorporated into $r_{\mathrm{proc}}^{(t)}$, followed by clipping, within-trajectory centering, and advantage reweighting. The execution-validity checks include an unsupported-constant check, which flags non-exempt literal arguments not supported by the task, initial context, previous observations, or reference constants. It does not require every argument to match the reference. Because aggregation precedes scarcity weighting, the strongest call credit and largest scarcity multiplier can arise from different calls in one action.

Scarcity weighting is nonnegative: $0\leq\omega_c\leq\kappa$ by Eq.~\ref{eq:scarcity}. APIs missed by all rollouts receive no match credit, and APIs reached by all rollouts have zero scarcity weight on first hits. The default multiplier for an action with no first hit is one. The weighting provides no credit for unvisited APIs.

\subsection{RL Baselines and Controlled Comparisons}
\label{app:baseline_adaptations}
\paragraph{Fine-grained credit assignment.}
GiGPO and SALT share the AppWorld Qwen3-4B SFT initialization, training pool, and evaluation protocol with EGPO. GiGPO groups actions by their preceding observation, using discount $\gamma=0.95$, local-advantage weight 1, and mean-only normalization. SALT compares the preceding history, action text, and resulting history using Qwen3-Embedding-0.6B, with a similarity threshold of 0.85 for each component and three action--observation pairs per history. Its group advantage averages the normalized trajectory advantages of the grouped action occurrences. Both methods map action advantages to generated tokens.

\paragraph{EGPO component studies and controls.}
\label{app:additional_controls}
In Table~\ref{tab:ablation_build}, \textbf{+Action Scoring} adds the clipped, within-trajectory-centered scores to the outcome advantage at $\lambda=0.6$, without scarcity weighting. \textbf{+Scarcity Weighting} retains this additive rule and applies the action-level scarcity multiplier before clipping and centering. Full EGPO retains scarcity and uses multiplicative reweighting at $\alpha=0.6$. In Table~\ref{tab:main_controls}, the additive sweep varies the coefficient under a shared SFT initialization, execution feedback, and evaluation protocol; the multiplicative-only control uses $\alpha=0.6$ without scarcity. The separate comparison at update~60 isolates scarcity weighting at the same training update. The training-rollout comparison in Figure~\ref{fig:training_diagnostics}(b) uses fixed addition with scarcity weighting.

\subsection{Computational Cost and Reproducibility}
\label{app:compute}
The original 4B/8B experiments use a single node of eight NVIDIA A800 GPUs (80 GB each), veRL~\citep{verl}, vLLM for rollout generation, and FSDP for the actor. Table~\ref{tab:compute} summarizes the approximate cost of training. The additional deterministic action scoring in EGPO incurs little overhead relative to rollout generation and policy optimization.

\begin{table}[t]
\centering
\small
\begin{tabular}{lcc}
\toprule
\textbf{Training segment} & \textbf{Approx. wall-clock (h)} & \textbf{GPU-hours} \\
\midrule
SFT (1{,}868 traj., 5 epochs) & $\sim$2.6 & 21 \\
Vanilla GRPO (60 updates) & $\sim$39 & 312 \\
EGPO (60 updates) & $\sim$39 & 312 \\
\midrule
\textbf{Total (SFT + 60 EGPO updates)} & $\sim$42 & \textbf{333} \\
\bottomrule
\end{tabular}
\caption{Approximate AppWorld training cost on eight A800 GPUs. Data generation is accounted for separately.}
\label{tab:compute}
\end{table}

AppWorld data synthesis is API-bound: generating and verifying the data with Qwen3-Max via DashScope uses approximately 90{,}000 model API calls (670M tokens) and three local GPU-hours for sandbox execution, with no human annotation. The synthesized data, trained SFT/RL models, and training scripts are planned for release upon publication.

\FloatBarrier

\subsection{Prompt Templates}
\label{app:prompts}
We provide paper-formatted prompts for the AppWorld experiments, retaining their decision rules, input fields, scoring ranges, and output formats but omitting implementation-specific serialization. The BFCL adapter presents tool schemas in a model-facing prompt and uses the official multi-turn checker~\citep{bfcl}.

\needroom{17\baselineskip}
\paragraph{Agent system prompt.}
The agent operates a Python REPL and discovers tools through three documentation APIs rather than receiving the complete tool list upfront.
\begin{small}
\begin{verbatim}
I am your supervisor and you are a super intelligent AI Assistant whose job is to
achieve my day-to-day tasks completely autonomously. To do this, you will need to
interact with app/s (e.g., spotify, venmo etc) using their associated APIs on my
behalf. For this you will undertake a *multi-step conversation* using a python REPL
environment. That is, you will write the python code and the environment will execute
it and show you the result, based on which, you will write python code for the next
step and so on, until you've achieved the goal.

# Three discovery APIs:
print(apis.api_docs.show_app_descriptions())
print(apis.api_docs.show_api_descriptions(app_name='X'))
print(apis.api_docs.show_api_doc(app_name='X', api_name='Y'))

Each code execution produces an output for subsequent calls. My name / email / phone
are provided per task.
Task: <task instruction>
\end{verbatim}
\end{small}

\needroom{12\baselineskip}
\paragraph{Per-step reasoning directive.}
The same directive is appended during expert data generation and RL rollouts to align reasoning with the executed code. No explicit reasoning-length constraint is imposed.
\begin{small}
\begin{verbatim}
## Reasoning requirement (per-step intention)
Before EACH Python code block, write a first-person intention inside
<thinking>...</thinking>. State what this step does and why, and where each key
argument comes from (user-provided / a value quoted from a specific previous API
response / computed -- show the logic).
Rules:
- The API you mention in thinking MUST match the API in the code block. Do NOT explore
  alternative paths in thinking -- commit to the action you will take.
- After </thinking>, give the ```python code block.
\end{verbatim}
\end{small}

\needroom{14\baselineskip}
\paragraph{Semantic verifier.}
During synthesis, Qwen3-Max (temperature 0.7, maximum output length 8{,}192 tokens) checks the completed expert trajectory against the task requirements. Its integer score is divided by 100 to obtain $s_{\mathrm{judge}}\in[0,1]$; the admission threshold is 0.85. This verification is distinct from the deterministic terminal reward during RL.
{\small\setlength{\baselineskip}{10pt}
\begin{verbatim}
You are an expert evaluator of tool-using agents. Evaluate whether the agent
successfully completes the user task.

# Inputs
## User Task
{task}
## Agent Trajectory
The trajectory contains the agent's actions and the resulting environment observations
in chronological order.
{trajectory}

# Evaluation Rules
Base the evaluation strictly on the provided trajectory. Do not assume or invent
unobserved actions or results. Assess correctness and execution efficiency against
the user task requirements, accepting any solution that satisfies them. When
identifying an error, cite the corresponding action or observation.
Follow these steps:
1. Relevance Determine whether the trajectory is materially related to the user task.
  If it is entirely unrelated, assign a score of 0 and stop.
2. Repetition Check whether the agent repeats the same or nearly identical action at
  least three times without obtaining new information or making progress. If this
  occurs in an otherwise relevant trajectory, the final score must not exceed 20.
3. Goal achievement Examine the complete trajectory and final result. Determine
  whether all requirements in the user task were satisfied correctly. Accept any valid
  execution path whose observed results satisfy those requirements.
In particular, verify:
- whether the required APIs were called;
- whether API arguments were correct and complete;
- whether paginated results were handled when necessary;
- whether observations support the claimed result;
- whether the final state satisfies the task; and
- whether failed, skipped, or invalid steps prevent completion.
Do not treat confident language or an unsupported final answer as evidence of
successful execution.
4. Execution quality Deduct points for runtime errors, failed tool calls, invalid
  code, unnecessary actions, redundant exploration, or substantial inefficiency.
  Calls made only to inspect API documentation are not considered unnecessary.

# Scoring
If the goal is achieved, assign a score from 60 to 100:
- 90--100: Correct, complete, and efficient, with no significant issue.
- 80--89: Correct, with only minor errors or inefficiencies.
- 70--79: Correct, but noticeably inefficient or with several unnecessary steps.
- 60--69: Correct, but with substantial execution or clarity issues.
If the goal is not achieved, assign a score from 0 to 40:
- 30--40: Incorrect, but showing meaningful progress along a valid path.
- 10--29: Incorrect, with major execution problems and limited progress.
- 1--9: Incorrect, with only minimal task-relevant progress.
- 0: Entirely irrelevant or unsuccessful.
Scores from 41 to 59 are not permitted. If repeated actions trigger the repetition
rule, the score must not exceed 20.

# Output Format
First provide a concise analysis grounded in specific actions and observations. Then
output exactly one integer score using:
<reward>SCORE</reward>
\end{verbatim}
}

\clearpage

\section{Data Construction and Evaluation Protocol}
\label{app:data_benchmarks}

\subsection{Data Generation and SFT Export}
\label{app:data_pipeline}
Table~\ref{tab:data_pipeline} reports task- and trajectory-level synthesis statistics. Section~\ref{subsec:data_curation} describes the three target-combination strategies and entity retrieval before instruction generation. Expert execution is checked for transition consistency and semantic completion; each task may yield multiple trajectories. SFT export applies a separate trajectory-score threshold, removes duplicates, and rejects malformed assistant turns or conversations not ending with an assistant message. SFT retains full reasoning and interaction traces, whereas RL references retain verified core operations.

\begin{table}[!t]
\centering\small
\setlength{\tabcolsep}{3pt}
\begin{minipage}[t]{0.44\linewidth}
\centering
\begin{tabular}{lr}
\toprule
\textbf{Stage} & \textbf{Count} \\
\midrule
Candidate tasks generated & 4{,}932 \\
Tasks after post-filtering & 3{,}696 \\
Trajectories collected & 8{,}018 \\

SFT-ready full trajectories & 1{,}868 \\
\bottomrule
\end{tabular}
\caption{AppWorld synthesis statistics.}
\label{tab:data_pipeline}
\end{minipage}\hfill
\begin{minipage}[t]{0.54\linewidth}
\centering
\begin{tabular}{lccc}
\toprule
\textbf{Split} & \textbf{Scenarios} & \textbf{Tasks} & \textbf{Used for} \\
\midrule
Train (official) & 35 & 90 & In RL pool \\
Synthesized & -- & 60 & In RL pool \\
Dev & 19 & 57 & Model selection \\
Test-normal & 56 & 168 & Final evaluation \\
\bottomrule
\end{tabular}
\caption{AppWorld dataset splits.}
\label{tab:appworld_splits}
\end{minipage}
\end{table}

\subsection{Reference Construction and Outcome Verification}
\label{app:ref_traj}
\paragraph{Reference extraction and expansion.}
After expert execution, semantic verification checks whether the observed trajectory satisfies the task requirements. Its extracted core sequence is then re-executed in a fresh sandbox. Successful sequences are serialized as Python code (\texttt{task.ground\_truth}); regular expressions extract full API names, application names, API names, and exact (application, API) pairs. The expanded reference set adds \texttt{show\_app\_descriptions} by default, \texttt{show\_api\_descriptions} for reference applications, and \texttt{show\_api\_doc} for reference pairs. A match requires a reference API name or a documentation query whose arguments match the relevant application or API pair. The ordered call sequence and exact pairs are retained to distinguish calls to different applications. State-changing, retrieval, and documentation APIs are weighted according to Table~\ref{tab:action_scores}; expected state changes are stored separately.

\paragraph{Deterministic outcome checks.}
Official AppWorld tasks use their native \texttt{evaluation.py}. For synthesized RL tasks, verified expert execution provides a database-change snapshot and, when applicable, an expected answer. Task-relevant changes define critical conditions, with permitted incidental changes recorded separately. All 60 synthesized RL tasks have semantically verified critical-change specifications fixed before RL. On submission, the deterministic checker evaluates required tables, records, field values, the expected answer if present, and task completion. All required conditions must pass for $R=1$; otherwise $R=0$. The LLM constructs and verifies these specifications during synthesis, not during RL evaluation.

\subsection{Dataset Splits and Evaluation}
\label{app:dataset}
\paragraph{AppWorld.}
Table~\ref{tab:appworld_splits} reports the splits; SFT export is detailed in Appendix~\ref{app:data_pipeline}. All synthesized tasks, expert trajectories, and RL references are constructed from training sandboxes and public API specifications. The main RL pool combines 90 official and 60 synthesized training tasks; the additional controlled comparisons use the official 90-task pool. Synthesized tasks reuse official training sandboxes rather than requiring newly constructed initial environments. We select checkpoints on the 57 official development tasks and evaluate TGC on 168 test-normal tasks.

\paragraph{BFCL multi-turn.}
We evaluate the four official subsets~\citep{bfcl}: \texttt{base}, \texttt{missing-function}, \texttt{missing-parameter}, and \texttt{long-context}. Each contains 200 instances, with matched indices corresponding to variants of the same 200 underlying scenarios. Official evaluation queries and reference solutions are excluded from SFT and RL. Checkpoints are selected on a separate synthetic validation set and evaluated with the official multi-turn checker. Qwen3-4B RL runs share the SFT initialization and task pool. Evaluation uses four rollouts per task at temperature 0.7.

\subsection{Data Synthesis Comparison Protocol}
\label{app:synthesis_protocol}
\paragraph{Coverage and generation yield.}
For targeted synthesis versus random exploration (Figure~\ref{fig:coverage}a), coverage counts distinct API names in retained solution code at matched retained-task budgets. In the APIGen-MT comparison, both methods use the same 90 AppWorld training sandboxes, API snapshot, teacher model, and 1,500 initial candidates. Our AppWorld adaptation of APIGen-MT uses blueprint construction, execution, committee review, and refinement, including supplementary verification of the original candidate pool. Both methods apply the same final trajectory-quality and semantic-admission checks. Business-API coverage counts distinct business functions in verified teacher demonstrations, excluding documentation and supervisor calls. Recorded token usage includes generation, verification, and teacher interaction for accepted and rejected candidates, but excludes separate attribution audits (Table~\ref{tab:synthesis_prefixes}).

\paragraph{Matched downstream training.}
The APIGen-MT corpus is expanded to provide 399 demonstrations per method. SFT uses the same backbone, supervised target-token budget, and update count. Subsequent EGPO uses the same official training tasks and reference sequences. Table~\ref{tab:synthesis_learning} reports the SFT results and subsequent best-checkpoint RL results.

\FloatBarrier

\section{Additional Empirical Analysis}
\label{app:behavioral}

\subsection{Training Dynamics and Diagnostic Metrics}
\label{app:rollouts}
\begin{figure}[!t]
\centering
\begin{subfigure}[t]{0.48\linewidth}
\centering
\includegraphics[width=\linewidth]{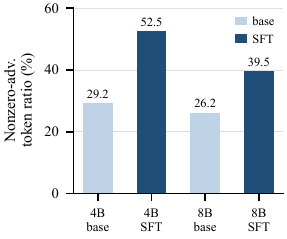}
\caption{Nonzero-advantage tokens with and without SFT.}
\label{fig:nonzero_tokens}
\end{subfigure}\hfill
\begin{subfigure}[t]{0.48\linewidth}
\centering
\includegraphics[width=\linewidth]{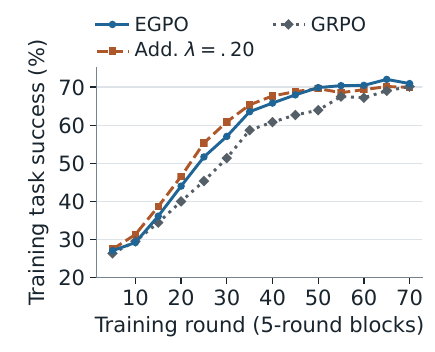}
\caption{Rollout success with matched 4B initialization and task pool.}
\label{fig:supp_training_rollouts}
\end{subfigure}
\caption{AppWorld training diagnostics. In (a), fewer than 30\% of tokens receive nonzero advantages without SFT. In (b), each point pools five rounds of 512 rollouts; the fixed-addition run uses $\lambda=0.2$ with scarcity weighting.}
\label{fig:training_diagnostics}
\end{figure}

Figure~\ref{fig:training_diagnostics} complements the main results by separating the effect of SFT on the availability of nonzero advantages from the evolution of rollout success under different RL rules. Table~\ref{tab:behavior} reports the component-study diagnostics: all-zero group ratio and reference-hit coverage are measured in the final batch, the redundant-loop rate at the end of training, and sign flips over the full run. Reference-hit coverage is the fraction of reference APIs called, averaged over trajectories with nonempty references. The additive variant uses $\lambda=0.6$ without scarcity, while full EGPO uses scarcity and $\alpha=0.6$.

\paragraph{Interaction behavior.}
Table~\ref{tab:rollout_behavior} gives the full mid-training metrics underlying Section~\ref{subsec:analysis}. The repetition trigger counts three or more consecutive calls to the same API, including specification queries. EGPO makes more state-changing calls and queries, with longer trajectories at this stage. The mid-training repetition-trigger ratio measures consecutive API reuse, whereas the end-of-training redundant-loop rate captures unproductive repetition (Table~\ref{tab:behavior}). These metrics provide complementary perspectives on the agent's interaction behavior.

\begin{table}[!t]
\centering
\small
\begin{tabular}{lcc}
\toprule
\textbf{Metric (per trajectory)} & \textbf{Vanilla} & \textbf{EGPO} \\
\midrule
API calls & 7.66 & 8.67 \\
Trajectory length (steps) & 14.7 & 16.5 \\
Specification-query calls & 4.32 & 5.72 \\
State-changing (write) calls & 2.44 & 2.87 \\
Visited API coverage & 0.80 & 0.82 \\
Same-API consecutive (mean) & 2.54 & 3.05 \\
Repetition-trigger ratio & 0.34 & 0.42 \\
\midrule
Outcome reward (mean) & 0.26 & 0.28 \\
\bottomrule
\end{tabular}
\caption{Mid-training AppWorld rollout metrics for the component-study runs. Call counts and trajectory lengths are reported per trajectory; a step may contain multiple calls.}
\label{tab:rollout_behavior}
\end{table}

\FloatBarrier
\subsection{Performance by Application}
\label{app:per_app}
Table~\ref{tab:per_app} reports the complete application breakdown for the component-study test runs. Gmail improves avg@4 but decreases best@4, illustrating that average success and coverage across multiple attempts need not improve together. Multi-app tasks (31 tasks involving at least two applications) improve avg@4 by 1.6 percentage points. The variation across applications, including the decrease on Simple Note, motivates further analysis by operation type.

\begin{table}[!t]
\centering
\small
\begin{tabular}{lcccccc}
\toprule
\textbf{App} & $n$ & \makecell{EGPO\\avg@4} & \makecell{EGPO\\best@4} & \makecell{Vanilla\\avg@4} & \makecell{Vanilla\\best@4} & $\Delta$avg \\
\midrule
file\_system & 27 & 34.3 & 48.1 & 22.2 & 44.4 & \textbf{+12.0} \\
venmo & 63 & 51.6 & 74.6 & 43.7 & 66.7 & \textbf{+7.9} \\
spotify & 45 & 69.4 & 91.1 & 62.2 & 82.2 & \textbf{+7.2} \\
phone & 22 & 55.7 & 95.5 & 55.7 & 86.4 & 0.0 \\
gmail & 15 & 23.3 & 33.3 & 15.0 & 46.7 & \textbf{+8.3} \\
todoist & 9 & 2.8 & 11.1 & 0.0 & 0.0 & +2.8 \\
splitwise & 12 & 6.2 & 25.0 & 8.3 & 25.0 & $-$2.1 \\
simple\_note & 24 & 53.1 & 70.8 & 62.5 & 83.3 & $-$9.4 \\
\midrule
\textbf{All (Test)} & 168 & \textbf{55.2} & \textbf{77.4} & \textbf{49.7} & \textbf{70.8} & \textbf{+5.5} \\
\bottomrule
\end{tabular}
\caption{AppWorld component-study test results by application (Qwen3-4B-Instruct). A multi-app task is counted in each involved application. Amazon is not the primary application of any test task.}
\label{tab:per_app}
\end{table}

\FloatBarrier
\subsection{Qualitative Analysis}
\label{app:case_study}
\begin{figure}[!t]
\centering
\includegraphics[width=0.93\linewidth]{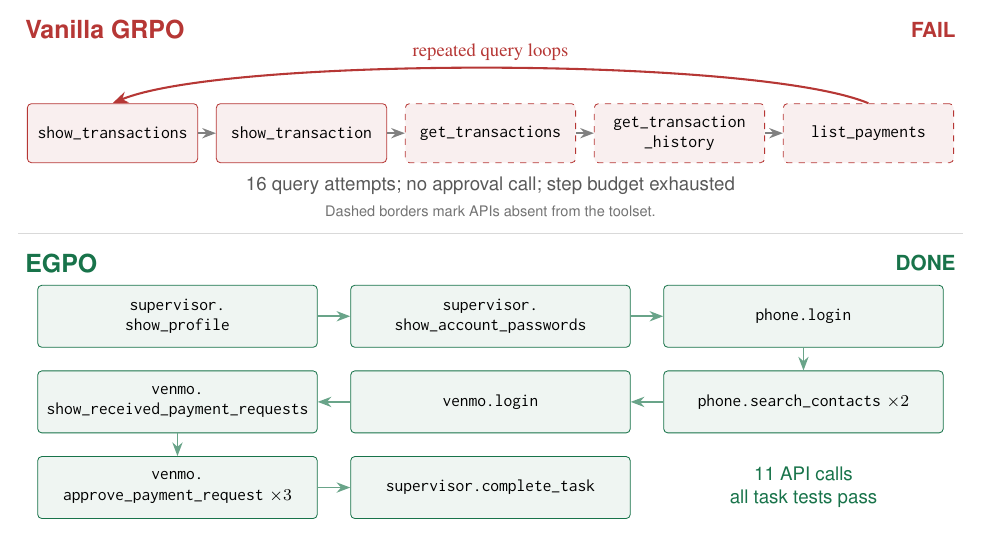}
\caption{AppWorld request-approval rollouts. GRPO loops over transaction queries without approving the requests; EGPO executes the required operations.}
\label{fig:case_study}
\end{figure}

\paragraph{Reaching task-critical operations.}
Figure~\ref{fig:case_study} illustrates a task requiring approval of pending Venmo requests from specified Phone contact groups. All four vanilla GRPO rollouts fail in query loops; the illustrated rollout makes 16 retrieval attempts without invoking the approval API. A successful EGPO rollout follows the cross-application dependencies and approves all three requests in 11 API calls. This example illustrates a shift from repeated information retrieval to task-critical state-changing operations.

\paragraph{Action-level credit in a composed task.}
In the Simple Note--Spotify task (Section~\ref{subsec:data_curation}), the verified sequence retrieves the note ``Inspirational Quotes Collection,'' binds identifiers to API outputs, and handles pagination to review all six eligible playlists. Six of eight sampled rollouts succeed, yielding outcome advantages of $+0.25$ and $-0.75$ for successes and failures. The failed example executes valid reviews but omits two targets beyond the default first page. The review-action advantages become $+0.32$ and $-0.58$ in the successful and failed examples, respectively.

\newpage
\subsection{Remaining Failures}
\label{app:failure_taxonomy}
Of the 168 component-study test tasks, 38 remain unsolved within four EGPO attempts: 33 query loops, three hallucinated APIs, and two state-inference errors. Examples include repeated payment-request queries after an insufficient-balance error and an incorrect aggregate amount after completing the interaction sequence. Recovery from environment errors and integration of observations remain important challenges.

\subsection{Alternative Successful Paths}
\label{app:alternative_paths}
Among 100 randomly sampled successful EGPO round-70 training trajectories (seed 20261112), three use an API absent from the reference. All belong to the same directory-compression template: the reference combines compression and deletion, whereas the alternatives call \texttt{delete\_directory} separately. One combines both calls in an action receiving compression credit; the other two deletion actions receive no match credit. All three receive successful outcome feedback. Multiple references could cover these alternatives.

\FloatBarrier

\section{Theoretical Analysis}
\label{app:theory}
\subsection{Probability of All-Zero Groups}
\label{app:theory:desert}
For $N$ independent binary-reward rollouts of a fixed query with success probability $p$, $K\sim\mathrm{Binomial}(N,p)$ counts successes. All mean-centered advantages vanish exactly when $K=0$ or $K=N$. Hence
\begin{equation}
\Pr(\text{all-zero})=(1-p)^N+p^N.
\label{eq:allzero_prob}
\end{equation}
In a stylized $T$-step task requiring every step to succeed independently with probability $\rho\in(0,1)$, $p=\rho^T$. For fixed $N$, $(1-\rho^T)^N+\rho^{TN}\to1$ as $T\to\infty$. Actual tasks need not satisfy step independence. Figures~\ref{fig:advantage_vanishing} and~\ref{fig:training_diagnostics}(a) report empirical signal availability.

\newpage
\subsection{Advantage Sum and Conditional Sign Preservation}
\label{app:theory:preserve}
For a trajectory of $T$ actions, define $d_t=r_{\mathrm{soft}}^{(t)}-\bar r_{\mathrm{soft}}$ and $\Delta=\max_t|d_t|\leq2$. The multiplicative factors in Eq.~\ref{eq:step_adv} are $1+\delta^{(t)}$, with $\delta^{(t)}=\alpha\operatorname{sgn}(A_o)d_t$ and $\alpha\geq0$. Because $\sum_t d_t=0$,
\begin{equation}
\sum_{t=1}^{T} A_s^{(t)}=A_o\left(T+\sum_{t=1}^{T}\delta^{(t)}\right)=TA_o.
\end{equation}
The identity holds regardless of factor signs and concerns action advantages, not their token-weighted sum or the policy gradient. If $A_o=0$, all $A_s^{(t)}$ are zero. Otherwise sign agreement holds for positive factors; since $|\delta^{(t)}|\leq\alpha\Delta$, a sufficient condition is
\begin{equation}
\alpha\Delta<1.
\label{eq:sign_bound}
\end{equation}
At $\alpha=0.6$, the observed $\Delta$ has mean 1.01, 99th percentile 1.49, and maximum 1.92. The sufficient bound holds at the 99th percentile ($0.894$) but not the maximum ($1.152$). Violating this bound does not imply a sign flip; Table~\ref{tab:behavior} reports near-zero empirical sign flips.

\subsection{Sign Conflicts under Fixed Addition}
\label{app:theory:additive}
The fixed-additive baseline uses $A_s^{(t)}=A_o+\lambda d_t$ with $\lambda>0$. In a mixed binary-reward group with exactly one success, each failed rollout has $A_o=-1/N$. It follows that a local score $d_t>1/(\lambda N)$ gives $A_s^{(t)}>0$ despite the negative outcome advantage. More generally, if every rollout has a nonzero outcome advantage, $\lambda\max_{b,t}|d_t^{(b)}|<\min_b|A_o^{(b)}|$ suffices for sign agreement. With binary rewards and a mixed-outcome group, $\min_b|A_o^{(b)}|\geq1/N$ and $|d_t^{(b)}|\leq2$, so $\lambda<1/(2N)$ is sufficient. For $N=8$, this bound includes $\lambda=0.06$, whereas at $\lambda=0.6$ the single-success sign-reversal threshold is approximately 0.21. Unlike EGPO, fixed addition can produce nonzero action advantages when $A_o=0$.

The empirical results in Table~\ref{tab:behavior} reflect this distinction between the two update rules. Under fixed addition, 11.9\% of action advantages disagree in sign with their outcome advantage, rising to 18.6\% on failed trajectories, whereas EGPO maintains a near-zero sign-disagreement rate throughout training.

\phantomsection
\section*{Broader Impact and Limitations}
\label{app:broader_impact}
Our synthesis method requires API specifications and executable training sandboxes. Reference matching may miss valid alternative operations, and EGPO cannot supply nonzero outcome advantages in homogeneous groups. Evaluation covers AppWorld and BFCL multi-turn; the detailed mechanism analysis uses the 4B AppWorld runs.

Our evaluation uses simulated environments and fictitious personas rather than live user data. Deploying agents for payments, email, or file operations requires authorization, safeguards, and rollback mechanisms beyond deterministic scoring.

\end{document}